%% file: main.tex
\pdfoutput=1
\documentclass{article}
\usepackage[utf8]{inputenc}
\usepackage[T1]{fontenc}
\usepackage{preprint,times}

\input{math_commands.tex}

\usepackage{caption}
\usepackage{url}
\usepackage{booktabs}
\usepackage{amsfonts}
\usepackage{nicefrac}
\usepackage{microtype}
\usepackage[table]{xcolor}
\usepackage{array}
\usepackage{tabularx}
\usepackage{algorithm}
\usepackage{algorithmic}
\usepackage{multirow}
\usepackage{makecell}
\usepackage{adjustbox}
\usepackage{pifont}
\usepackage{amsmath}
\usepackage{amssymb}
\usepackage{mathtools}
\usepackage{amsthm}
\usepackage{enumitem}
\usepackage[hidelinks]{hyperref}

\newcommand{\cmark}{\ding{51}}
\newcommand{\xmark}{\ding{55}}

\theoremstyle{plain}
\newtheorem{theorem}{Theorem}[section]

\newtheorem{lemma}[theorem]{Lemma}

\theoremstyle{definition}

\theoremstyle{remark}

\hypersetup{
  pdftitle={ProtoCIL: Class-Incremental Learning for Protein Representations with Adaptive Prototypes},
  pdfauthor={Ziyuan Gao}
}

\title{ProtoCIL: Class-Incremental Learning for Protein Representations with Adaptive Prototypes}

\author{%
  Ziyuan Gao\\
  Department of Computer Science and Technology\\
  University of Cambridge
}

\begin{document}

\maketitle

\begin{abstract}
Protein function annotations continually expand as new enzyme classes are discovered, requiring models to incorporate new classes without retraining from scratch. Yet class-incremental learning for protein function prediction remains underexplored, especially under frozen protein encoders with highly heterogeneous embedding geometries. We present the first systematic benchmark for protein class-incremental learning, covering two enzyme datasets, five frozen protein encoders, and thirteen representative CIL baselines. Our benchmark reveals that no fixed-granularity approach, whether shared covariance, random projection, or learned subspace, scales reliably across encoders and class counts. We propose ProtoCIL, a training-free prototype method that adaptively decides how many covariance groups to share over frozen protein embeddings for Mahalanobis classification. ProtoCIL derives its target group count from intrinsic rank and sample size, then refines groups incrementally through validation-based splits as new classes arrive. ProtoCIL achieves the highest average accuracy on both datasets, 74.9\% on Enzyme Reaction and 72.9\% on EC Number. These results demonstrate that adapting the number of shared covariance groups to each encoder provides an effective principle for protein class-incremental learning.
\end{abstract}

\input{sec/1_intro}
\input{sec/2_related_work}
\input{sec/3_pipeline}
\input{sec/4_method}
\input{sec/5_experiment}
\input{sec/6_conclusion}

\clearpage

\input{sec/7_statement}

\clearpage

\bibliography{references}
\bibliographystyle{preprint}

\clearpage
\appendix
\renewcommand{\thetheorem}{C.\arabic{theorem}}
\input{sec/appendix}

\end{document}

%% file: math_commands.tex
\usepackage{amsmath,amsfonts,bm}

\def\eqref#1{equation~\ref{#1}}

\def\1{\bm{1}}

\DeclareMathAlphabet{\mathsfit}{\encodingdefault}{\sfdefault}{m}{sl}
\SetMathAlphabet{\mathsfit}{bold}{\encodingdefault}{\sfdefault}{bx}{n}



%% file: sec/1_intro.tex
\section{Introduction}
\label{sec:introduction}

\textbf{Why protein CIL?}
The label space of protein function annotation keeps expanding. The IUBMB enzyme list alone has introduced nearly 3,000 new EC numbers since 2010, about 175 per year~\citep{mcdonald2009explorenz}, and functional databases such as Swiss-Prot incorporate these new classes with every release~\citep{uniprot2023uniprot}.
A deployed function prediction model therefore faces a recurring need to recognize newly defined enzyme classes. Retraining from scratch after each release is costly, as its cost grows with the size of the accumulated database~\citep{masana2022class, sledzieski2025copep}, and may be infeasible when earlier training data are proprietary or no longer accessible.
Class-incremental continual learning (CIL) offers a natural solution: the model absorbs new classes progressively while retaining discriminative ability on previously learned ones~\citep{masana2022class}.
Despite extensive study of CIL in computer vision~\citep{rebuffi2017icarl, buzzega2020dark}, no systematic investigation of class-incremental learning exists for protein function prediction.

\begin{figure}[t]
\centering
\includegraphics[width=0.65\columnwidth]{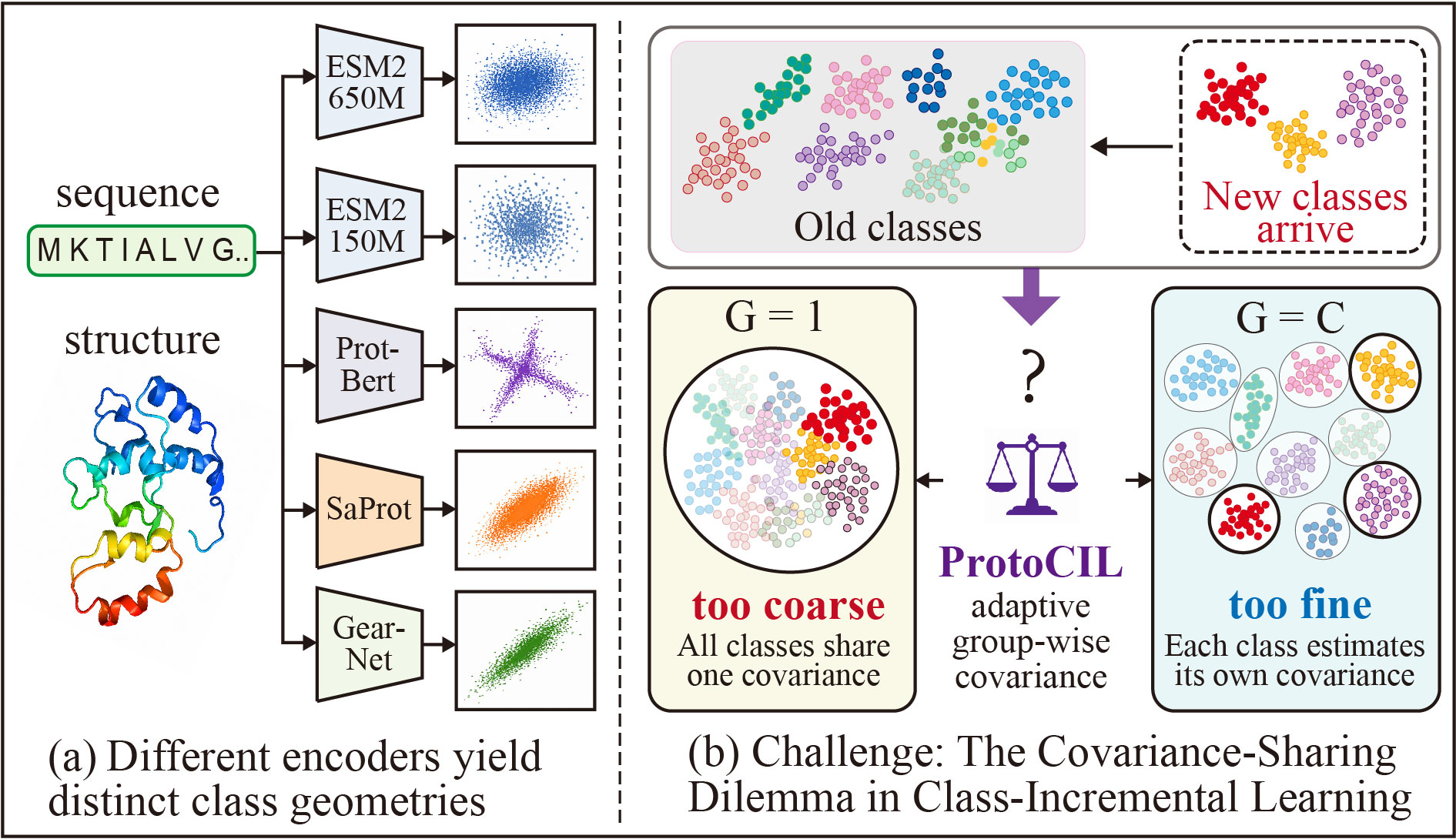}
\caption{Motivation of ProtoCIL. Frozen protein encoders induce heterogeneous class geometries, making covariance modeling difficult as new classes arrive.}
\label{fig:motivation}
\end{figure}

\textbf{Challenges of protein CIL.}
Directly transferring CIL methods from vision to proteins faces three domain-specific challenges.
First, the protein domain features multiple pretrained encoders spanning fundamentally different architectural paradigms: sequence-based protein language models~\citep{lin2023evolutionary, elnaggar2022prottrans}, structure-based graph neural networks~\citep{zhang2023protein}, and fusion models that combine both modalities~\citep{su2024saprot}.
These encoders produce embedding spaces with different dimensionalities, scales, and geometric properties, causing the same CIL strategy to yield dramatically different performance across encoders.
Second, existing CIL methods have hyperparameters that implicitly depend on the geometry of the embedding space.
A regularization strength~\citep{kirkpatrick2017overcoming} or replay buffer size~\citep{chaudhry2019tiny} that works well for one encoder may cause classifier collapse on another, requiring per-encoder tuning that defeats the purpose of a plug-and-play continual learning system.
Third, proteins possess a natural hierarchical functional taxonomy (e.g., the four-level EC number hierarchy~\citep{webb1992enzyme}), where enzymes within the same functional family share catalytic mechanisms and active-site geometry.
This domain-specific structure could provide biological priors for CIL strategy design, but current methods have not exploited it.

\textbf{This paper makes three contributions:}

\textbf{First benchmark for protein CIL.}
We establish a class-incremental learning benchmark for protein function prediction under the frozen-encoder regime, covering two datasets, five frozen encoders spanning three architectural paradigms, and thirteen baseline CIL methods across 130 evaluation configurations. The benchmark reveals that gradient-based CIL methods lose their stability advantage under frozen encoders, and that no fixed-granularity approach scales reliably to thousands of classes.

\textbf{ProtoCIL: adaptive covariance grouping for protein CIL.}
We propose ProtoCIL, a training-free prototype-based method for adaptive Mahalanobis classification over frozen protein embeddings, without per-encoder tuning.
ProtoCIL partitions classes into covariance groups whose number is derived in closed form from shrinkage estimation theory~\citep{ledoit2004well, chen2010shrinkage}, and grows incrementally as new classes arrive. The grouping naturally aligns with the structure of protein embedding spaces, where functionally related enzymes share similar variance patterns.

\textbf{State-of-the-art performance across encoders and scales.}
ProtoCIL achieves the best average accuracy across 10 encoder-dataset configurations. It also exceeds the Joint MLP reference on both datasets without any backpropagation or replay buffer.

%% file: sec/2_related_work.tex
\section{Related work}

Protein representation learning has rapidly shifted from task-specific supervised models to general-purpose pretrained encoders. Sequence-based protein language models such as TAPE, ESM, ESM2, and ProtTrans show that large-scale self-supervised pretraining can encode structural and functional signals from protein sequences~\citep{rao2019tape,rives2021biological,lin2023evolutionary,elnaggar2022prottrans}, while structure-aware models such as GearNet, SaProt, and PST further incorporate geometric or structural information into protein representations~\citep{zhang2023protein,su2024saprot,chen2024pst}. These representations are widely used for protein annotation tasks, including enzyme function prediction and EC-number classification. 
However, protein annotation is typically evaluated under fixed-label settings in existing benchmarks~\citep{rao2019tape,yu2023enzyme}, and therefore does not explicitly address the continual emergence of new functional classes.
In parallel, class-incremental learning studies how to incorporate new classes while preserving old-class performance~\citep{masana2022class}, with classical approaches relying on regularization, replay, or exemplar memory~\citep{kirkpatrick2017overcoming,rebuffi2017icarl,chaudhry2019tiny,buzzega2020dark,gao2026prompt}. Recent pretrained-model-based CIL methods shift the focus from representation learning to adaptation over strong pretrained features, including prompt tuning, classifier alignment, random projections, and ensemble-based adaptation~\citep{wang2022dualprompt,smith2023coda,zhang2023slca,mcdonnell2023ranpac,wang2024ease,sun2025mos,gao2026medpeft}. Yet these methods are primarily designed for vision representations rather than protein embeddings. Prototype-based classifiers offer a natural way to add new classes without retraining encoders~\citep{mensink2013distance}, but reliable covariance modeling remains difficult in high-dimensional protein embedding spaces, where class-wise estimates are sample-limited and global covariance can ignore heterogeneous functional geometry. Shared-covariance LDA heads such as Deep SLDA~\citep{hayes2020lifelong} and first-session adaptation~\citep{panos2023first}, and their kernel extension KLDA~\citep{momeni2025continual}, update in closed form without replay and are strong over frozen features, but they pool one covariance across all classes and cannot adapt its granularity to the encoder. This leaves open the problem of class-incremental learning over frozen pretrained protein representations under evolving functional label spaces. See Appendix A for details.

%% file: sec/3_pipeline.tex
\section{Protein CIL Benchmark}
\label{sec:benchmark}

Despite extensive study of class-incremental learning in computer vision, systematic CIL evaluation remains largely unexplored in protein science. This gap is important because protein encoders differ substantially in architecture, dimensionality, and intrinsic geometry, making it unclear which CIL paradigms can handle such heterogeneity. We therefore construct a benchmark with thirteen representative CIL baselines, two enzyme datasets, and five frozen protein encoders, yielding 130 evaluation configurations. It builds on the setup of our earlier benchmark~\citep{gao2026vision} and extends it with additional baselines and homology-controlled evaluation.

\paragraph{Benchmark Construction}
\label{sec:bench_design}

We evaluate on two enzyme function prediction datasets that probe complementary failure modes. Enzyme Reaction~\citep{gligorijevic2021structure, zhang2023protein} provides a moderate-scale setting with 348 classes and approximately 43 samples per class, where shared-covariance prototype methods have sufficient data to estimate reliable statistics. EC Number~\citep{yu2023enzyme} drastically raises the difficulty: 3{,}932 classes with a mean of only 16 samples per class creates precisely the sample-starved regime where covariance estimation collapses. This combination tests whether any single method can maintain reliable performance across both regimes. Appendix~D further evaluates splits with at most 50\% and 30\% sequence identity between training and test proteins. Both datasets are originally multi-label, but most proteins carry a single enzymatic function (over 88\% in every split). Following the standard single-label CIL setting, we assign each protein one label, taking the argmax of the label vector for Enzyme Reaction and the first annotation for EC Number, and exclude samples without matched structures for the structure-dependent encoders.

We include five frozen protein encoders with different geometric properties: sequence-based models ESM2-650M ($d{=}1280$), ESM2-150M ($d{=}640$)~\citep{lin2023evolutionary}, and ProtBert ($d{=}1024$)~\citep{elnaggar2022prottrans}; structure-based GearNet-Edge ($d{=}3072$)~\citep{zhang2023protein}; and sequence-structure fusion model SaProt ($d{=}1280$)~\citep{su2024saprot}.
All encoders remain frozen throughout training. This frozen-encoder regime is now standard practice in CIL methods built on pretrained backbones~\citep{zhou2024continual, zhou2023revisiting}: it isolates the effect of the CIL strategy from encoder adaptation, preserves the quality of pretrained representations, and avoids the computational overhead of per-task fine-tuning.

We compare against baselines spanning regularization (EWC~\citep{kirkpatrick2017overcoming}), replay (Replay~\citep{chaudhry2019tiny}, iCaRL~\citep{rebuffi2017icarl}, DER++~\citep{buzzega2020dark}, RER~\citep{lin2024rer}), projection (RanPAC~\citep{mcdonnell2023ranpac}), subspace (EASE~\citep{wang2024ease}), and prototype-based approaches (NCM~\citep{mensink2013distance}, FeCAM~\citep{goswami2024fecam}, Deep SLDA~\citep{hayes2020lifelong}, and KLDA~\citep{momeni2025continual}), plus Naive (lower bound) and Joint MLP (joint training reference). For FeCAM we report both the configuration of the original paper, FeCAM (orig.), and a ridge-regularized shared covariance, FeCAM (ridge). All hyperparameters are fixed across every encoder-dataset configuration to avoid per-setting tuning. To verify that this setting does not disadvantage the baselines, we also tune key hyperparameters of RanPAC, FeCAM (orig.), and DER++ per encoder on a held-out validation split (Appendix D).

Classes are partitioned into seven phases by EC first digit, each representing a distinct catalytic mechanism. Phases are also largely disjoint in sequence space: only 2.9\% of Enzyme Reaction and 1.4\% of EC Number proteins share more than 50\% sequence identity with any protein from a different phase (Appendix B.5). This defines our main biologically structured phase construction, while additional random-class, finer-EC, mixed-hierarchy, and temporal protocols are evaluated in the experiments. Phase order is shuffled per random seed, except under the temporal protocol, which follows chronological order, and all methods within the same seed observe the same order. 
After each phase, accuracy is evaluated on test samples from all observed phases, yielding an accuracy matrix $R \in \mathbb{R}^{T \times T}$.
From this matrix we compute three standard metrics~\citep{masana2022class}:
 Average accuracy measures final retained performance~\citep{lopez2017gradient}, forgetting measures degradation from the best historical performance~\citep{chaudhry2018riemannian}, and plasticity measures new-class acquisition at each phase:
\begin{subequations}
\label{eq:cil_metrics}
\begin{align}
\mathrm{AvgAcc} &= \frac{1}{T}\sum_{j=0}^{T-1} R[T{-}1][j],
\label{eq:avg_acc}\\
\mathrm{Fgt} &= \frac{1}{T-1}\sum_{j=0}^{T-2}
\left(\max_{i\in[j,T-2]} R[i][j] - R[T{-}1][j]\right),
\label{eq:forgetting}\\
\mathrm{Plast} &= \frac{1}{T}\sum_{i=0}^{T-1} R[i][i].
\label{eq:plasticity}
\end{align}
\end{subequations}

Dataset statistics, encoder extraction details, and baseline configurations are provided in Appendix~B. The benchmark reveals two patterns that collectively motivate our approach:

\paragraph{Stability is the bottleneck, and gradient-based mechanisms cannot solve it.}
Under frozen encoders, all gradient-based methods achieve near-identical plasticity between 72\% and 78\% on EC Number for sequence-based encoders, yet their average accuracies span a large range. Since the frozen encoder provides representations expressive enough to absorb new classes, the differentiating factor is how well each method preserves old knowledge. However, gradient-based stability mechanisms cannot address this gap: RER~\citep{lin2024rer}, which monitors gradient conflicts to adaptively adjust replay strength, closely matches vanilla Replay across all configurations. When the encoder is frozen, gradients flow only through a small MLP head, making gradient-conflict signals less informative for stability. This suggests that effective stability must come from the embedding geometry.

\paragraph{No single non-adaptive strategy scales to thousands of classes.}
Prototype-based classification with Mahalanobis distance operates directly on embedding geometry without backpropagation, making it well suited to the frozen-encoder setting. FeCAM~\citep{goswami2024fecam} confirms this at moderate scale on Enzyme Reaction, but its single shared covariance cannot represent the geometric diversity of thousands of classes on EC Number. RanPAC~\citep{mcdonnell2023ranpac} avoids covariance estimation entirely via random projection, achieving strong accuracy on sequence-based encoders but collapsing on high-dimensional GearNet ($d{=}3072$). EASE~\citep{wang2024ease} learns per-task subspaces but its adapter-based features lack the geometric modeling needed for fine-grained enzyme discrimination. That is: no fixed-granularity approach, whether a single covariance, a random projection, or a learned subspace, can adapt to the heterogeneous geometry of diverse protein encoders and class scales. An encoder-agnostic approach that adapts to both geometry and scale is needed.

These two observations establish the design constraints for ProtoCIL: exploit embedding geometry rather than training dynamics for stability, and partition covariance structure adaptively rather than relying on a single shared estimate.

%% file: sec/4_method.tex
\section{Method}
\label{sec:Method}

\begin{figure*}[h]
\centering
\includegraphics[width=\textwidth]{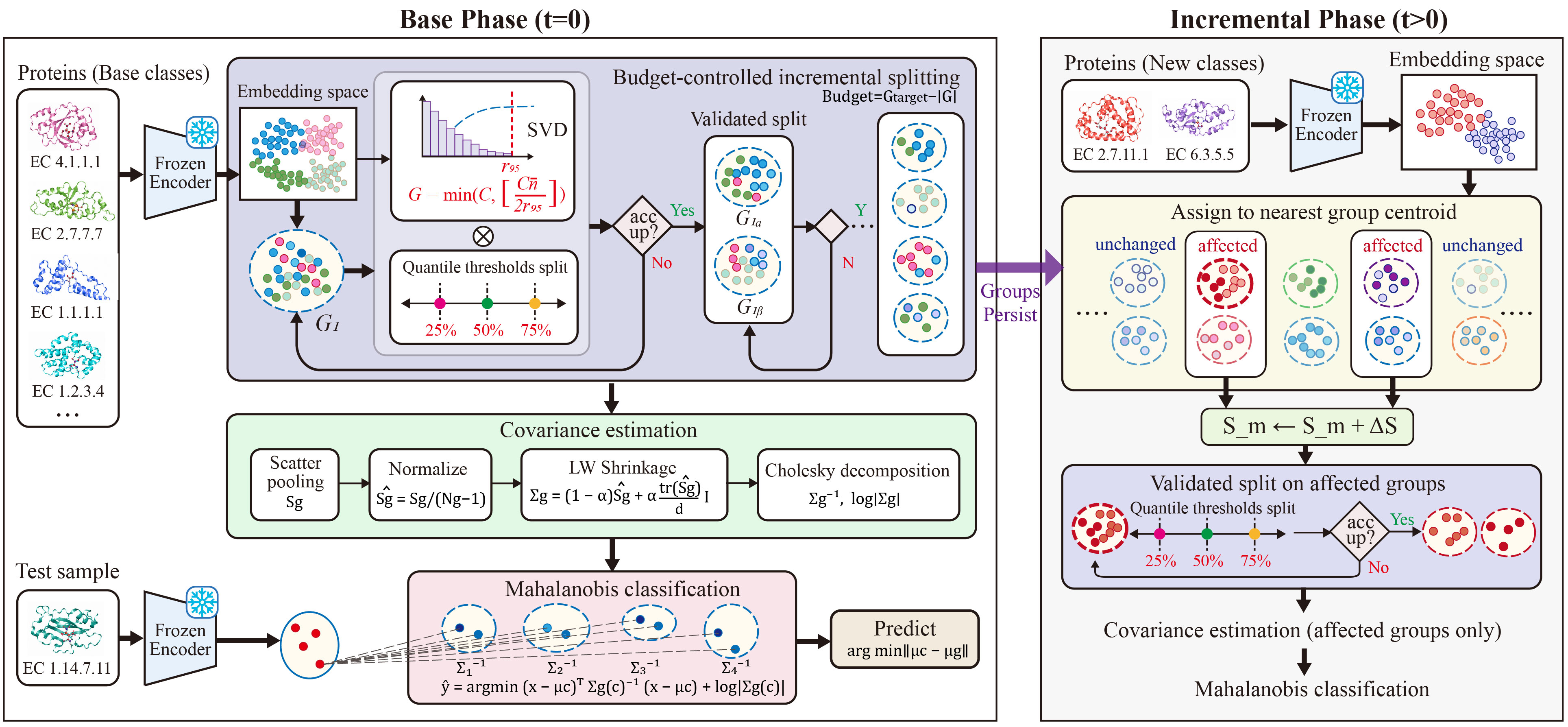} 
\caption{Overview of ProtoCIL Framework. }
\label{fig:ProtoCIL}
\end{figure*}

\subsection{Problem Formulation}
\label{sec:formulation}

We consider class-incremental learning over a sequence of $T$ phases $\mathcal{P} = \{P_0, P_1, \ldots, P_{T-1}\}$, where each phase $P_t$ introduces a disjoint set of new classes. A frozen pretrained protein encoder $f_\theta$ maps each protein to a $d$-dimensional embedding $\mathbf{x} = f_\theta(\text{protein}) \in \mathbb{R}^d$. After observing phase $P_t$, the system must classify any query protein over all classes seen so far, $\mathcal{C}_{\leq t} = \bigcup_{i=0}^{t} P_i$, using frozen embeddings and maintained class statistics.
Each functional class may contain only tens of training samples while $d$ ranges from 640 to 3072 depending on the encoder. The core challenge is therefore to design a classifier that exploits the covariance structure of protein embeddings while remaining statistically well-posed under these sample constraints, 
and that can incorporate new classes without altering previously learned class prototypes.

\subsection{Incremental Grouping}
\label{sec:grouping}

To address the sample insufficiency described above, we organise classes into groups that share a single covariance model, and grow these groups incrementally as new phases arrive.
For each class $c$ with $n_c$ training embeddings $\{\mathbf{x}_i\}_{i=1}^{n_c}$, we compute a prototype (class mean)~\citep{mensink2013distance, rebuffi2017icarl} and a within-class scatter matrix:
\begin{equation}
\boldsymbol{\mu}_c = \frac{1}{n_c}\sum_{i=1}^{n_c}\mathbf{x}_i, \qquad \mathbf{S}_c = \sum_{i=1}^{n_c}(\mathbf{x}_i - \boldsymbol{\mu}_c)(\mathbf{x}_i - \boldsymbol{\mu}_c)^\top
\label{eq:prototype_scatter}
\end{equation}
where $\boldsymbol{\mu}_c \in \mathbb{R}^d$ is the prototype and $\mathbf{S}_c \in \mathbb{R}^{d \times d}$ captures the spread of class $c$ around its mean.
With per-class samples far below $d$, class-wise covariances as used in FeCAM~\citep{goswami2024fecam} are unreliable, while a single shared covariance cannot capture thousands of heterogeneous classes. We therefore pool scatter matrices within each group, interpolating between these two extremes, as functionally related protein classes tend to share similar variance structure~\citep{wang2025splm, holm2023tree}:

\begin{equation}
\mathbf{S}_g = \sum_{c \in g} \mathbf{S}_c
\label{eq:scatter}
\end{equation}

In the base phase ($t{=}0$), all classes are placed into a single group ($G{=}1$). Only a small portion of the function space has been observed and the data does not support finer partitioning.
 When a subsequent phase introduces new classes, each new class $c$ is assigned to the group whose centroid (mean of member prototypes) is nearest in Euclidean distance:
\begin{equation}
g(c) = \arg\min_{g \in \mathcal{G}} \|\boldsymbol{\mu}_c - \bar{\boldsymbol{\mu}}_g\|
\label{eq:assign}
\end{equation}
where $\bar{\boldsymbol{\mu}}_g = \frac{1}{|g|}\sum_{c' \in g}\boldsymbol{\mu}_{c'}$ is the centroid of group $g$ and $|g|$ is the number of member classes. This nearest-centroid rule exploits the tendency of protein encoders to embed functionally related proteins nearby: a newly arriving oxidoreductase subclass, for instance, will naturally fall close to the group already containing other oxidoreductases. The group's scatter matrix is updated incrementally via $\mathbf{S}_g \leftarrow \mathbf{S}_g + \mathbf{S}_c$.
Groups that did not receive new classes and are not split remain unchanged: their scatter matrices and all derived quantities are preserved. Old class prototypes never change, and a group's covariance changes only when new classes join it or when a validated split refines it (Section~\ref{sec:group_count}). ProtoCIL keeps embeddings of past training samples to support such splits, which is a form of feature storage, but it stores no raw proteins and performs no replay training or gradient updates. This is important because covariance models established for well-characterised enzyme families in earlier phases should not be affected by unrelated classes arriving later.

\subsection{Target Group Count and Splitting}
\label{sec:group_count}

The group covariance is estimated via the Ledoit\text{--}Wolf (LW) shrinkage estimator~\citep{ledoit2004well}, which regularises the normalised sample covariance $\hat{\mathbf{S}}_g = \mathbf{S}_g / (N_g - 1)$ (where $N_g$ is the total number of samples in group $g$) by mixing it with an isotropic target:
\begin{equation}
\boldsymbol{\Sigma}_g = (1-\alpha)\,\hat{\mathbf{S}}_g + \alpha \, \frac{\mathrm{tr}(\hat{\mathbf{S}}_g)}{d}\,\mathbf{I}
\label{eq:lw}
\end{equation}
The shrinkage intensity $\alpha \in [0,1]$ is computed from the data via the Oracle Approximating Shrinkage (OAS) formula~\citep{chen2010shrinkage}, requiring no manual tuning. When $\alpha$ is small, the sample covariance dominates and directional structure is preserved; as $\alpha \to 1$, the estimate collapses to a scaled identity that retains no directional information. We require $\alpha < 1/2$ so that the sample covariance contributes strictly more than the isotropic regulariser. When the data concentrates on a low-dimensional subspace, the OAS shrinkage intensity simplifies to (see Appendix C):
\begin{equation}
\alpha \approx \frac{r_{95}}{N_g}
\label{eq:alpha_approx}
\end{equation}
where $r_{95}$ is the \emph{intrinsic rank}~\citep{jolliffe2002principal}: the smallest number of principal components explaining 95\% of pooled within-class variance, computed via SVD of the class-centered embedding matrix from all seen classes:
\begin{equation}
r_{95} = \min\left\{r : \frac{\sum_{i=1}^{r}\sigma_i^2}{\sum_{j=1}^{d}\sigma_j^2} \geq 0.95\right\}
\label{eq:r95}
\end{equation}
$\sigma_1 \geq \sigma_2 \geq \cdots \geq \sigma_d$ are the singular values of the centered embedding matrix. The value of $r_{95}$ is encoder-dependent and is recomputed after each phase as new classes arrive.

Substituting \eqref{eq:alpha_approx} into the constraint $\alpha < 1/2$ yields $N_g > 2\,r_{95}$. With $G$ groups over $C$ classes of mean size $\bar{n}$, each group has on average $N_g = C\bar{n}/G$ samples:
\begin{equation}
G_{\mathrm{target}} = \min\!\Big(C,\;\Big\lfloor \frac{C\,\bar{n}}{2\,r_{95}} \Big\rceil\Big)
\label{eq:G}
\end{equation}
All quantities are computed from data and updated after each phase. As a secondary guard, if $C\bar{n}/G_{\mathrm{target}} < d$, the sample covariance is rank-deficient and its null space carries no group-specific discriminative information. In this case we halve $G_{\mathrm{target}}$ repeatedly until $C\bar{n}/G_{\mathrm{target}} \geq d$ or $G_{\mathrm{target}}{=}1$. $G_{\mathrm{target}}$ is not imposed all at once but serves as a ceiling for the number of splits.

\paragraph{Split budget.} Directly imposing $G_{\mathrm{target}}$ groups at once would require re-partitioning all existing classes, disrupting previously learned covariance models. Instead, we allow the number of groups to grow incrementally toward $G_{\mathrm{target}}$ through a split budget mechanism. After each phase, $G_{\mathrm{target}}$ is recomputed and the \emph{split budget} is:
\begin{equation}
B = \max(0,\; G_{\mathrm{target}} - |\mathcal{G}|)
\label{eq:budget}
\end{equation}
where $|\mathcal{G}|$ is the current number of groups. Splits are only attempted when $B > 0$, so the number of groups grows toward but never exceeds $G_{\mathrm{target}}$.

\paragraph{Validated multi-directional splitting.} When a group contains at least $M_{\mathrm{split}}$ member classes, it is eligible for splitting:
\begin{equation}
M_{\mathrm{split}} = 2\,\max(2, \lceil 2\,r_{95}/\bar{n}\rceil)
\label{eq:msplit}
\end{equation}
ensures both child groups retain enough samples for reliable covariance estimation (see Appendix C for derivation).
For each eligible group, we center its member prototypes and compute a thin SVD. The top $k = \min(r_{95}, 5, |g| {-} 1)$ principal directions are examined as candidate split axes. Along each direction, split points at the 25th, 50th, and 75th percentiles of projected prototype values are evaluated, yielding up to $3k$ (at most 15) candidate partitions per group.
A held-out subset (10\% of training samples, reserved per class before prototype computation) serves as the validation set for split decisions only. The candidate partition achieving the highest classification accuracy on this subset is selected, and the split is accepted only if accuracy exceeds the pre-split baseline. Accuracy is computed on the held-out samples of all classes in the group together, not class by class. Newly created groups enter the queue for further splitting in breadth-first order until no beneficial splits remain or the budget is exhausted. Since $G_{\mathrm{target}}$ is only an upper bound, validation decides how many groups each encoder actually uses.

\subsection{Mahalanobis Classification}
\label{sec:classifier}

After grouping and splitting are complete for a given phase, the prototype and scatter matrix of every class are recomputed from all of its training samples, including the held-out subset, and each group's covariance $\boldsymbol{\Sigma}_g$ is finalised via \eqref{eq:lw}, and its inverse (precision matrix) $\boldsymbol{\Sigma}_g^{-1}$ and log-determinant $\log|\boldsymbol{\Sigma}_g|$ are obtained via Cholesky decomposition. A query embedding $\mathbf{x}$ is then classified over all seen classes:
\begin{equation}
\hat{y} = \arg\min_{c \in \mathcal{C}_{\leq t}} \; (\mathbf{x} - \boldsymbol{\mu}_c)^\top \boldsymbol{\Sigma}_{g(c)}^{-1} (\mathbf{x} - \boldsymbol{\mu}_c) + \log|\boldsymbol{\Sigma}_{g(c)}|
\label{eq:mahalanobis}
\end{equation}
The quadratic form measures distance using the group's learned metric, where directions of high within-group variance are down-weighted and compact directions become more discriminative. The log-determinant normalises scores across groups with different covariance volumes, which is essential when groups contain varying numbers of classes or exhibit different variance scales.

%% file: sec/5_experiment.tex
\section{Experiments}
\label{sec:experiments}

\begin{table*}[t]
\centering
\caption{Benchmark results across two datasets and five encoders. Encoder-specific results are reported as mean $\pm$ std over 3 seeds. The Avg column is the arithmetic mean over the five encoder means. \textbf{Bold} and \underline{underline} mark the best and second best result in each column (excluding Naive and Joint MLP). FeCAM (orig.) follows the configuration of the original paper; FeCAM (ridge) uses a ridge-regularized shared covariance. Deep SLDA uses a single shared covariance updated sample by sample, and KLDA applies LDA over random Fourier features.}
\label{tab:main}
\small
\setlength{\tabcolsep}{3pt}
\resizebox{\textwidth}{!}{%
\renewcommand{\arraystretch}{0.98}
\begin{tabular}{ll | cccccc | cccccc}
\toprule
& & \multicolumn{6}{c}{\textbf{Enzyme Reaction (348 classes)}} & \multicolumn{6}{c}{\textbf{EC Number (3,932 classes)}} \\
\cmidrule(lr){3-8} \cmidrule(lr){9-14}
& & ESM2 & ESM2 & GearNet & & & & ESM2 & ESM2 & GearNet & & & \\
\textbf{Cat.} & \textbf{Method} & 650M & 150M & Edge & SaProt & ProtBert & Avg & 650M & 150M & Edge & SaProt & ProtBert & Avg \\
\midrule

\multicolumn{14}{c}{\textbf{\textit{Average Accuracy (\%) $\uparrow$}}}\\
\midrule
\textit{Lower} & Naive & 13.7\tiny{$\pm$0.5} & 12.6\tiny{$\pm$1.5} & 7.4\tiny{$\pm$1.4} & 13.4\tiny{$\pm$0.7} & 10.7\tiny{$\pm$0.5} & 11.6 & 19.0\tiny{$\pm$0.9} & 18.3\tiny{$\pm$1.1} & 9.5\tiny{$\pm$1.3} & 16.7\tiny{$\pm$0.7} & 16.8\tiny{$\pm$0.8} & 16.1 \\
\cmidrule{1-14}
\textit{Joint} & Joint MLP & 73.9\tiny{$\pm$0.8} & 69.1\tiny{$\pm$0.8} & 52.1\tiny{$\pm$1.1} & 71.2\tiny{$\pm$0.4} & 65.5\tiny{$\pm$0.3} & 66.4 & 73.7\tiny{$\pm$0.3} & 71.3\tiny{$\pm$0.8} & 55.6\tiny{$\pm$0.1} & 72.0\tiny{$\pm$1.0} & 71.8\tiny{$\pm$0.8} & 68.9 \\
\cmidrule{1-14}
\textit{Reg.} & EWC & 21.8\tiny{$\pm$4.0} & 17.7\tiny{$\pm$4.1} & 6.9\tiny{$\pm$1.1} & 20.8\tiny{$\pm$4.0} & 15.0\tiny{$\pm$1.8} & 16.4 & 32.2\tiny{$\pm$1.7} & 27.4\tiny{$\pm$1.4} & 9.8\tiny{$\pm$1.5} & 25.6\tiny{$\pm$0.7} & 30.6\tiny{$\pm$3.1} & 25.1 \\
\cmidrule{1-14}
\multirow{4}{*}{\textit{Replay}}
& Replay & 57.2\tiny{$\pm$2.0} & 52.5\tiny{$\pm$1.5} & 34.5\tiny{$\pm$1.9} & 53.9\tiny{$\pm$0.6} & 44.9\tiny{$\pm$1.9} & 48.6 & 50.4\tiny{$\pm$1.1} & 46.3\tiny{$\pm$1.1} & 26.6\tiny{$\pm$1.7} & 44.1\tiny{$\pm$0.7} & 45.4\tiny{$\pm$1.3} & 42.6 \\
& iCaRL & 62.5\tiny{$\pm$0.6} & 56.4\tiny{$\pm$0.8} & 36.9\tiny{$\pm$0.8} & 60.1\tiny{$\pm$0.8} & 51.2\tiny{$\pm$0.4} & 53.4 & 54.3\tiny{$\pm$3.6} & 52.4\tiny{$\pm$5.0} & 27.7\tiny{$\pm$2.2} & 49.7\tiny{$\pm$4.5} & 50.2\tiny{$\pm$3.9} & 46.9 \\
& DER++ & 66.8\tiny{$\pm$3.1} & 61.2\tiny{$\pm$5.2} & 33.1\tiny{$\pm$2.7} & 62.0\tiny{$\pm$1.8} & 54.7\tiny{$\pm$5.0} & 55.6 & 59.9\tiny{$\pm$5.9} & 53.6\tiny{$\pm$6.8} & 31.3\tiny{$\pm$5.7} & 52.2\tiny{$\pm$7.2} & 54.0\tiny{$\pm$6.6} & 50.2 \\
& RER & 56.4\tiny{$\pm$1.4} & 52.3\tiny{$\pm$2.1} & 34.6\tiny{$\pm$1.6} & 54.6\tiny{$\pm$1.0} & 45.8\tiny{$\pm$1.8} & 48.7 & 50.6\tiny{$\pm$1.2} & 45.8\tiny{$\pm$1.6} & 26.7\tiny{$\pm$2.0} & 44.5\tiny{$\pm$0.5} & 45.4\tiny{$\pm$1.3} & 42.6 \\
\cmidrule{1-14}
\textit{Subsp.} & EASE & 55.4\tiny{$\pm$0.8} & 49.9\tiny{$\pm$0.8} & 29.4\tiny{$\pm$1.0} & 53.0\tiny{$\pm$0.9} & 43.7\tiny{$\pm$0.8} & 46.3 & 44.1\tiny{$\pm$0.7} & 43.8\tiny{$\pm$0.4} & 29.3\tiny{$\pm$0.2} & 44.3\tiny{$\pm$0.7} & 38.5\tiny{$\pm$0.2} & 40.0 \\
\cmidrule{1-14}
\textit{Proj.} & RanPAC & 74.3\tiny{$\pm$0.0} & 70.5\tiny{$\pm$0.0} & 21.8\tiny{$\pm$0.0} & \underline{73.5}\tiny{$\pm$0.0} & 65.8\tiny{$\pm$0.0} & 61.2 & 71.2\tiny{$\pm$0.0} & 65.9\tiny{$\pm$0.0} & 24.8\tiny{$\pm$0.0} & 66.5\tiny{$\pm$0.0} & 59.9\tiny{$\pm$0.0} & 57.7 \\
\cmidrule{1-14}
\multirow{5}{*}{\textit{Proto.}}
& NCM & 19.6\tiny{$\pm$0.0} & 15.4\tiny{$\pm$0.0} & 19.9\tiny{$\pm$0.0} & 27.9\tiny{$\pm$0.0} & 10.9\tiny{$\pm$0.0} & 18.7 & 38.7\tiny{$\pm$0.0} & 36.1\tiny{$\pm$0.0} & 23.0\tiny{$\pm$0.0} & 33.0\tiny{$\pm$0.0} & 12.4\tiny{$\pm$0.0} & 28.6 \\
& FeCAM (ridge) & 75.0\tiny{$\pm$0.0} & 67.1\tiny{$\pm$0.0} & 43.4\tiny{$\pm$0.0} & 72.5\tiny{$\pm$0.0} & \underline{69.6}\tiny{$\pm$0.0} & 65.5 & 43.0\tiny{$\pm$0.0} & 38.3\tiny{$\pm$0.0} & 23.1\tiny{$\pm$0.0} & 33.9\tiny{$\pm$0.0} & 16.9\tiny{$\pm$0.0} & 31.0 \\
& FeCAM (orig.) & 61.9\tiny{$\pm$0.0} & 49.6\tiny{$\pm$0.0} & 35.5\tiny{$\pm$0.0} & 60.1\tiny{$\pm$0.0} & 38.4\tiny{$\pm$0.0} & 49.1 & 71.8\tiny{$\pm$0.0} & 65.5\tiny{$\pm$0.0} & 39.1\tiny{$\pm$0.0} & 64.3\tiny{$\pm$0.0} & 51.0\tiny{$\pm$0.0} & 58.3 \\
& Deep SLDA & 71.0\tiny{$\pm$0.1} & 64.6\tiny{$\pm$0.1} & 43.7\tiny{$\pm$0.1} & 73.2\tiny{$\pm$0.6} & 68.2\tiny{$\pm$0.1} & 64.2 & 70.1\tiny{$\pm$0.4} & 70.6\tiny{$\pm$0.6} & 45.6\tiny{$\pm$0.1} & 73.0\tiny{$\pm$0.0} & 67.2\tiny{$\pm$0.8} & 65.3 \\
& KLDA & \underline{78.1}\tiny{$\pm$0.6} & \underline{73.5}\tiny{$\pm$0.2} & \underline{55.5}\tiny{$\pm$0.8} & \underline{73.5}\tiny{$\pm$0.4} & 67.7\tiny{$\pm$0.5} & \underline{69.6} & \underline{76.3}\tiny{$\pm$0.5} & \underline{73.0}\tiny{$\pm$0.5} & \underline{52.1}\tiny{$\pm$0.5} & \underline{73.7}\tiny{$\pm$0.7} & \underline{67.3}\tiny{$\pm$0.5} & \underline{68.5} \\
\cmidrule{1-14}
\rowcolor{gray!15} \textit{Ours} & \textbf{ProtoCIL} & \textbf{81.8}\tiny{$\pm$1.3} & \textbf{78.2}\tiny{$\pm$0.6} & \textbf{63.0}\tiny{$\pm$0.0} & \textbf{78.9}\tiny{$\pm$0.5} & \textbf{72.4}\tiny{$\pm$1.8} & \textbf{74.9} & \textbf{80.0}\tiny{$\pm$0.2} & \textbf{76.9}\tiny{$\pm$0.2} & \textbf{57.0}\tiny{$\pm$0.0} & \textbf{77.8}\tiny{$\pm$0.5} & \textbf{72.8}\tiny{$\pm$1.7} & \textbf{72.9} \\

\midrule
\multicolumn{14}{c}{\textbf{\textit{Forgetting (\%) $\downarrow$}}}\\
\midrule
\textit{Lower} & Naive & 76.3\tiny{$\pm$1.2} & 73.3\tiny{$\pm$1.5} & 54.9\tiny{$\pm$3.0} & 73.3\tiny{$\pm$0.9} & 68.9\tiny{$\pm$1.0} & 69.3 & 68.0\tiny{$\pm$1.4} & 66.0\tiny{$\pm$1.6} & 58.2\tiny{$\pm$1.6} & 68.6\tiny{$\pm$1.3} & 68.1\tiny{$\pm$1.1} & 65.8 \\
\cmidrule{1-14}
\textit{Reg.} & EWC & 66.5\tiny{$\pm$4.6} & 66.4\tiny{$\pm$3.9} & 53.9\tiny{$\pm$2.4} & 65.2\tiny{$\pm$4.7} & 62.5\tiny{$\pm$1.8} & 62.9 & 51.8\tiny{$\pm$2.0} & 55.0\tiny{$\pm$1.4} & 57.0\tiny{$\pm$1.5} & 57.6\tiny{$\pm$0.3} & 51.6\tiny{$\pm$3.2} & 54.6 \\
\cmidrule{1-14}
\multirow{4}{*}{\textit{Replay}}
& Replay & 23.0\tiny{$\pm$2.5} & 24.7\tiny{$\pm$2.1} & 24.2\tiny{$\pm$1.3} & 25.3\tiny{$\pm$0.2} & 28.0\tiny{$\pm$1.2} & 25.0 & 31.0\tiny{$\pm$1.8} & 33.2\tiny{$\pm$0.9} & 36.9\tiny{$\pm$1.8} & 36.1\tiny{$\pm$1.1} & 34.2\tiny{$\pm$1.1} & 34.3 \\
& iCaRL & 16.3\tiny{$\pm$1.4} & 20.1\tiny{$\pm$2.3} & 21.0\tiny{$\pm$1.9} & 17.4\tiny{$\pm$1.5} & 19.8\tiny{$\pm$1.3} & 18.9 & 24.5\tiny{$\pm$5.0} & 24.2\tiny{$\pm$6.5} & 36.4\tiny{$\pm$2.5} & 28.2\tiny{$\pm$5.8} & 26.8\tiny{$\pm$4.8} & 28.0 \\
& DER++ & 12.7\tiny{$\pm$1.0} & 15.3\tiny{$\pm$3.1} & 23.2\tiny{$\pm$1.9} & 15.3\tiny{$\pm$1.1} & 16.0\tiny{$\pm$1.1} & 16.5 & 19.5\tiny{$\pm$2.3} & 22.4\tiny{$\pm$2.6} & 28.6\tiny{$\pm$1.7} & 23.2\tiny{$\pm$2.3} & 22.8\tiny{$\pm$2.9} & 23.3 \\
& RER & 24.5\tiny{$\pm$1.9} & 25.7\tiny{$\pm$2.9} & 22.6\tiny{$\pm$0.6} & 24.4\tiny{$\pm$1.0} & 27.2\tiny{$\pm$0.8} & 24.9 & 31.2\tiny{$\pm$1.7} & 33.0\tiny{$\pm$1.5} & 36.7\tiny{$\pm$2.0} & 35.4\tiny{$\pm$1.2} & 34.0\tiny{$\pm$1.2} & 34.1 \\
\cmidrule{1-14}
\textit{Subsp.} & EASE & 11.0\tiny{$\pm$2.0} & 9.9\tiny{$\pm$3.4} & 12.7\tiny{$\pm$2.0} & 11.6\tiny{$\pm$1.7} & 9.8\tiny{$\pm$1.7} & 11.0 & 7.0\tiny{$\pm$1.0} & 6.1\tiny{$\pm$0.8} & 6.0\tiny{$\pm$1.3} & 6.9\tiny{$\pm$1.4} & 7.1\tiny{$\pm$1.0} & 6.6 \\
\cmidrule{1-14}
\textit{Proj.} & RanPAC & 6.8\tiny{$\pm$2.1} & 6.1\tiny{$\pm$1.8} & 7.3\tiny{$\pm$3.8} & 4.0\tiny{$\pm$1.7} & 5.7\tiny{$\pm$2.5} & 6.0 & 6.1\tiny{$\pm$0.9} & 6.4\tiny{$\pm$1.2} & \textbf{3.3}\tiny{$\pm$1.1} & 5.5\tiny{$\pm$1.3} & 7.0\tiny{$\pm$1.4} & 5.7 \\
\cmidrule{1-14}
\multirow{5}{*}{\textit{Proto.}}
& NCM & \underline{3.4}\tiny{$\pm$1.2} & \underline{3.1}\tiny{$\pm$1.0} & 8.4\tiny{$\pm$2.1} & 6.1\tiny{$\pm$2.2} & \underline{2.9}\tiny{$\pm$0.7} & 4.8 & \underline{2.3}\tiny{$\pm$1.1} & \underline{2.6}\tiny{$\pm$1.0} & 4.5\tiny{$\pm$1.6} & \textbf{2.8}\tiny{$\pm$0.9} & \textbf{2.0}\tiny{$\pm$0.7} & \underline{2.9} \\
& FeCAM (ridge) & 5.8\tiny{$\pm$1.6} & 8.0\tiny{$\pm$0.9} & 9.8\tiny{$\pm$2.6} & 5.6\tiny{$\pm$0.7} & 6.1\tiny{$\pm$1.2} & 7.1 & 2.9\tiny{$\pm$1.3} & 3.6\tiny{$\pm$1.6} & 4.6\tiny{$\pm$1.6} & 3.2\tiny{$\pm$1.1} & 3.7\tiny{$\pm$1.4} & 3.6 \\
& FeCAM (orig.) & 7.2\tiny{$\pm$2.0} & 7.6\tiny{$\pm$1.3} & 8.4\tiny{$\pm$2.8} & 6.2\tiny{$\pm$0.8} & 5.6\tiny{$\pm$0.3} & 7.0 & 3.3\tiny{$\pm$1.1} & 3.0\tiny{$\pm$0.7} & 4.4\tiny{$\pm$1.6} & 3.4\tiny{$\pm$1.2} & 3.6\tiny{$\pm$1.0} & 3.6 \\
& Deep SLDA & 6.0\tiny{$\pm$1.4} & 8.3\tiny{$\pm$0.7} & 9.8\tiny{$\pm$2.7} & 5.2\tiny{$\pm$0.7} & 7.3\tiny{$\pm$1.4} & 7.3 & 5.7\tiny{$\pm$0.7} & 5.0\tiny{$\pm$1.5} & 5.1\tiny{$\pm$2.0} & 4.1\tiny{$\pm$1.3} & 5.7\tiny{$\pm$1.4} & 5.1 \\
& KLDA & \textbf{2.1}\tiny{$\pm$0.8} & 3.6\tiny{$\pm$1.0} & \textbf{4.2}\tiny{$\pm$2.4} & \textbf{2.5}\tiny{$\pm$1.1} & \textbf{2.2}\tiny{$\pm$1.1} & \textbf{2.9} & 3.1\tiny{$\pm$0.5} & 3.6\tiny{$\pm$0.7} & 4.3\tiny{$\pm$1.0} & 3.0\tiny{$\pm$0.8} & 4.0\tiny{$\pm$1.1} & 3.6 \\
\cmidrule{1-14}
\rowcolor{gray!15} \textit{Ours} & \textbf{ProtoCIL} & 3.7\tiny{$\pm$1.8} & \textbf{2.7}\tiny{$\pm$0.4} & \underline{5.2}\tiny{$\pm$2.5} & \underline{3.8}\tiny{$\pm$1.6} & 5.9\tiny{$\pm$2.5} & \underline{4.3} & \textbf{1.8}\tiny{$\pm$0.6} & \textbf{1.8}\tiny{$\pm$0.5} & \underline{3.5}\tiny{$\pm$1.1} & \underline{2.9}\tiny{$\pm$0.2} & \underline{3.2}\tiny{$\pm$1.5} & \textbf{2.6} \\

\midrule
\multicolumn{14}{c}{\textbf{\textit{Plasticity (\%) $\uparrow$}}}\\
\midrule
\textit{Lower} & Naive & 79.1\tiny{$\pm$0.7} & 75.4\tiny{$\pm$0.8} & 54.4\tiny{$\pm$1.6} & 76.3\tiny{$\pm$0.4} & 69.7\tiny{$\pm$0.3} & 71.0 & 77.3\tiny{$\pm$0.6} & 74.9\tiny{$\pm$0.3} & 59.4\tiny{$\pm$0.8} & 75.5\tiny{$\pm$0.4} & 75.1\tiny{$\pm$0.2} & 72.5 \\
\cmidrule{1-14}
\textit{Reg.} & EWC & 78.9\tiny{$\pm$0.2} & 74.7\tiny{$\pm$0.9} & 53.1\tiny{$\pm$1.1} & 76.6\tiny{$\pm$0.1} & 68.6\tiny{$\pm$0.8} & 70.4 & 76.6\tiny{$\pm$0.6} & 74.6\tiny{$\pm$0.4} & 58.7\tiny{$\pm$1.0} & 75.0\tiny{$\pm$0.7} & \underline{74.8}\tiny{$\pm$0.4} & \underline{71.9} \\
\cmidrule{1-14}
\multirow{4}{*}{\textit{Replay}}
& Replay & 76.9\tiny{$\pm$0.3} & 73.7\tiny{$\pm$1.1} & 52.0\tiny{$\pm$2.6} & 75.1\tiny{$\pm$0.4} & 68.7\tiny{$\pm$0.6} & 69.3 & 77.0\tiny{$\pm$0.9} & 74.7\tiny{$\pm$0.4} & 57.9\tiny{$\pm$0.4} & 75.0\tiny{$\pm$0.3} & 74.6\tiny{$\pm$0.4} & \underline{71.9} \\
& iCaRL & 76.3\tiny{$\pm$0.6} & 73.6\tiny{$\pm$2.2} & 53.4\tiny{$\pm$2.5} & 74.5\tiny{$\pm$0.7} & 68.1\tiny{$\pm$0.8} & 69.2 & 75.3\tiny{$\pm$0.9} & 73.2\tiny{$\pm$0.6} & \underline{58.8}\tiny{$\pm$0.1} & 73.8\tiny{$\pm$0.7} & 73.2\tiny{$\pm$0.3} & 70.9 \\
& DER++ & 76.5\tiny{$\pm$1.7} & 73.6\tiny{$\pm$2.6} & 48.8\tiny{$\pm$1.2} & 73.8\tiny{$\pm$1.5} & 67.0\tiny{$\pm$3.1} & 67.9 & 76.6\tiny{$\pm$4.1} & 72.8\tiny{$\pm$4.7} & 55.1\tiny{$\pm$3.9} & 71.9\tiny{$\pm$5.2} & 73.4\tiny{$\pm$4.0} & 70.0 \\
& RER & 77.3\tiny{$\pm$0.2} & 74.3\tiny{$\pm$0.7} & 50.4\tiny{$\pm$2.6} & 75.0\tiny{$\pm$0.2} & 68.8\tiny{$\pm$0.9} & 69.2 & 77.3\tiny{$\pm$0.3} & 74.1\tiny{$\pm$0.6} & 57.7\tiny{$\pm$0.4} & 74.9\tiny{$\pm$0.6} & 74.5\tiny{$\pm$0.3} & 71.7 \\
\cmidrule{1-14}
\textit{Subsp.} & EASE & 64.2\tiny{$\pm$1.4} & 58.4\tiny{$\pm$2.1} & 40.3\tiny{$\pm$2.4} & 62.9\tiny{$\pm$0.6} & 51.8\tiny{$\pm$1.4} & 55.5 & 50.0\tiny{$\pm$1.6} & 49.0\tiny{$\pm$0.6} & 34.4\tiny{$\pm$0.9} & 50.1\tiny{$\pm$1.4} & 44.5\tiny{$\pm$0.8} & 45.6 \\
\cmidrule{1-14}
\textit{Proj.} & RanPAC & \underline{80.1}\tiny{$\pm$1.8} & \underline{75.7}\tiny{$\pm$1.5} & 27.6\tiny{$\pm$3.1} & 76.8\tiny{$\pm$1.4} & 70.5\tiny{$\pm$1.9} & 66.1 & 76.4\tiny{$\pm$0.8} & 71.4\tiny{$\pm$1.0} & 27.6\tiny{$\pm$0.9} & 71.2\tiny{$\pm$1.1} & 65.9\tiny{$\pm$1.2} & 62.5 \\
\cmidrule{1-14}
\multirow{5}{*}{\textit{Proto.}}
& NCM & 22.6\tiny{$\pm$1.0} & 18.1\tiny{$\pm$0.9} & 27.0\tiny{$\pm$1.8} & 33.1\tiny{$\pm$1.9} & 13.4\tiny{$\pm$0.6} & 22.8 & 40.6\tiny{$\pm$0.9} & 38.4\tiny{$\pm$0.9} & 26.9\tiny{$\pm$1.3} & 35.4\tiny{$\pm$0.8} & 14.2\tiny{$\pm$0.6} & 31.1 \\
& FeCAM (ridge) & 80.0\tiny{$\pm$1.4} & 73.9\tiny{$\pm$0.8} & 51.8\tiny{$\pm$2.2} & 77.2\tiny{$\pm$0.5} & \underline{74.8}\tiny{$\pm$1.0} & \underline{71.5} & 45.5\tiny{$\pm$1.1} & 41.3\tiny{$\pm$1.3} & 27.0\tiny{$\pm$1.4} & 36.7\tiny{$\pm$0.9} & 20.1\tiny{$\pm$1.2} & 34.1 \\
& FeCAM (orig.) & 68.0\tiny{$\pm$1.7} & 56.1\tiny{$\pm$1.2} & 42.8\tiny{$\pm$2.4} & 65.4\tiny{$\pm$0.7} & 43.2\tiny{$\pm$0.3} & 55.1 & 74.7\tiny{$\pm$0.9} & 68.0\tiny{$\pm$0.6} & 42.9\tiny{$\pm$1.4} & 67.2\tiny{$\pm$1.0} & 54.0\tiny{$\pm$0.9} & 61.4 \\
& Deep SLDA & 76.2\tiny{$\pm$1.2} & 71.6\tiny{$\pm$0.5} & 52.1\tiny{$\pm$2.4} & \underline{77.7}\tiny{$\pm$0.2} & 74.3\tiny{$\pm$1.1} & 70.4 & 74.9\tiny{$\pm$0.5} & 74.9\tiny{$\pm$0.7} & 50.0\tiny{$\pm$1.8} & \underline{76.5}\tiny{$\pm$1.1} & 72.0\tiny{$\pm$0.4} & 69.7 \\
& KLDA & 76.2\tiny{$\pm$2.0} & 72.3\tiny{$\pm$1.8} & \underline{54.8}\tiny{$\pm$3.5} & 72.3\tiny{$\pm$1.1} & 65.1\tiny{$\pm$2.6} & 68.1 & \underline{78.9}\tiny{$\pm$0.6} & \underline{76.1}\tiny{$\pm$0.6} & 55.8\tiny{$\pm$0.9} & 76.2\tiny{$\pm$1.1} & 70.6\tiny{$\pm$1.2} & 71.5 \\
\cmidrule{1-14}
\rowcolor{gray!15} \textit{Ours} & \textbf{ProtoCIL} & \textbf{84.6}\tiny{$\pm$0.9} & \textbf{80.2}\tiny{$\pm$0.6} & \textbf{67.4}\tiny{$\pm$2.2} & \textbf{81.9}\tiny{$\pm$0.7} & \textbf{77.1}\tiny{$\pm$2.4} & \textbf{78.2} & \textbf{81.4}\tiny{$\pm$0.5} & \textbf{78.3}\tiny{$\pm$0.3} & \textbf{59.9}\tiny{$\pm$0.9} & \textbf{80.2}\tiny{$\pm$0.7} & \textbf{75.4}\tiny{$\pm$1.1} & \textbf{75.1} \\

\bottomrule
\end{tabular}
}
\end{table*}

\begin{figure*}[t]
\centering
\includegraphics[width=\textwidth]{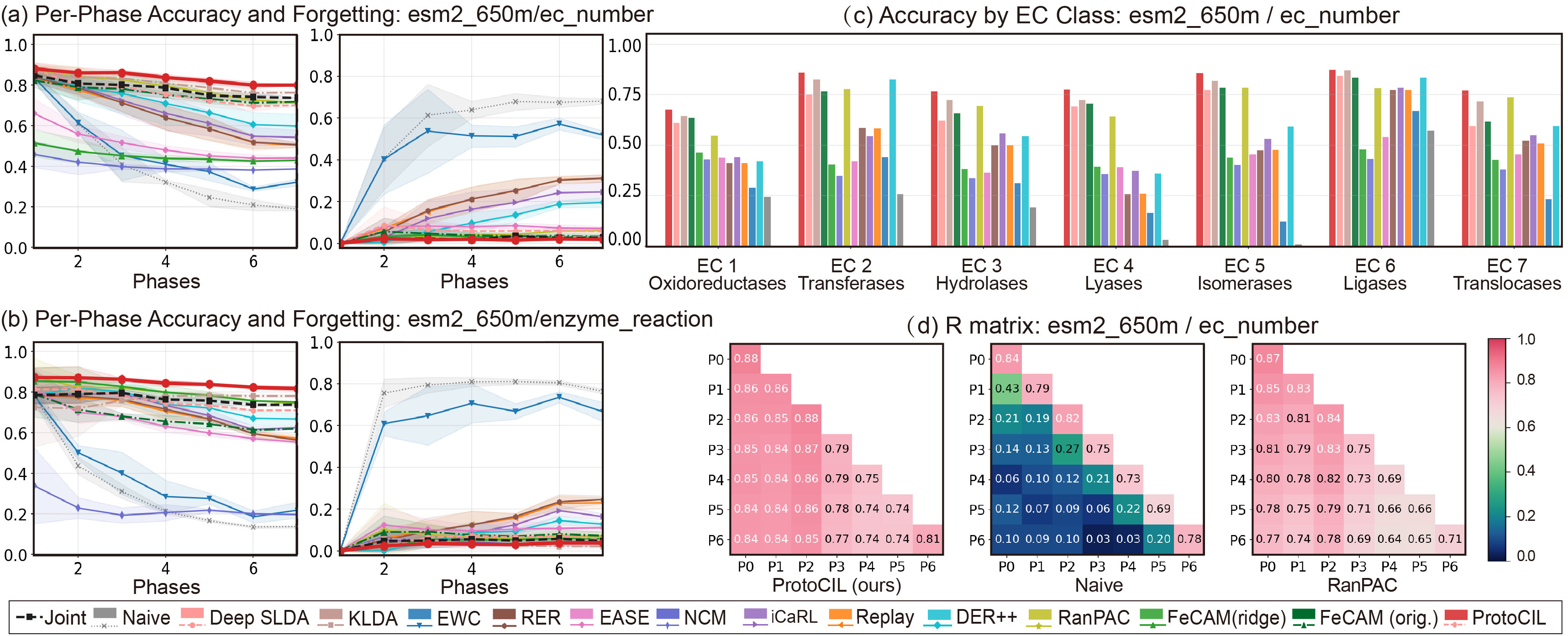}
\caption{Results with ESM2-650M. (a, b) Average accuracy and forgetting over phases on EC Number and Enzyme Reaction. (c) Final accuracy by EC class on EC Number. (d) Phase-wise accuracy matrices on EC Number.}
\label{fig:acc_fgt}
\end{figure*}

\paragraph{Overall Results.} Table~\ref{tab:main} summarizes the main results. ProtoCIL achieves the highest average accuracy on both datasets, reaching 74.9\% on Enzyme Reaction and 72.9\% on EC Number, 5.3\% and 4.4\% above the strongest baseline, and it leads in every encoder-dataset configuration, by 2.8\% to 7.5\%. It also attains the highest average plasticity of 78.2\% and 75.1\% and the lowest average forgetting on EC Number, 2.6\%. Fitting ProtoCIL on all data at once gives almost the same accuracy as the incremental run, within 0.1\% on average on both datasets, so phase-by-phase learning costs ProtoCIL almost nothing, unlike gradient-based methods.
On EC Number, replay-based methods forget over 20\%, while other low-forgetting methods reach at most 68.5\% accuracy. NCM confirms that frozen prototype classification is stable, forgetting only 4.8\% and 2.9\%, but reaches just 18.7\% and 28.6\% accuracy, more than 44\% below ProtoCIL. Even with per-encoder tuning, the strongest baselines reach only 71.3\% and 60.0\%, below ProtoCIL without tuning, as shown in Table~\ref{tab:tuning} of Appendix D. Figure~\ref{fig:acc_fgt} shows the phase-wise accuracy, forgetting, and stability, with results for all encoders in Figures~\ref{fig:ecnumber_curves}--\ref{fig:appendix_rmatrix} of Appendix D.

\paragraph{Computational efficiency.} Table~\ref{tab:efficiency} compares efficiency on EC Number with the ESM2-650M encoder. ProtoCIL reaches 80.0\% accuracy with 1.0\% forgetting, requiring no backpropagation or replay training. Its storage is higher due to per-group covariance matrices and stored embeddings, but it avoids trainable model expansion. Among baselines, KLDA reaches the next-best accuracy, and RanPAC requires the largest storage for its Gram matrix. The backpropagation-free prototype baselines, NCM and both FeCAM variants, also forget little, but ProtoCIL is 8.2\% more accurate than the best of them. ProtoCIL's runtime is dominated by covariance updates over its groups.

\begin{table}[t]
\centering
\begin{minipage}[t]{0.48\textwidth}
\centering
\caption{Efficiency benchmark on EC Number with ESM2-650M at seed 0. ProtoCIL's storage includes its stored embeddings.}
\label{tab:efficiency}
\vspace{2pt}
\scriptsize
\setlength{\tabcolsep}{2pt}
\renewcommand{\arraystretch}{0.9}
\begin{tabular}{l | cc | cccc}
\toprule
\textbf{Method} & \textbf{Acc $\uparrow$} & \textbf{Fgt $\downarrow$} & \textbf{BP} & \textbf{Buffer} & \textbf{Storage/MB} & \textbf{Time/s} \\
\midrule
Naive            & 25.1 & 58.2 & \checkmark & 0 & 20.4 & 47.3 \\
EWC              & 34.3 & 45.9 & \checkmark & 0 & 305.7 & 128.0 \\
Replay           & 40.0 & 41.0 & \checkmark & 500 & 22.8 & 62.8 \\
iCaRL            & 48.1 & 29.7 & \checkmark & 2000 & 50.5 & 151.4 \\
DER++            & 52.1 & 24.4 & \checkmark & 500 & 30.3 & 76.7 \\
RER              & 37.5 & 43.1 & \checkmark & 500 & 22.8 & 76.1 \\
EASE             & 47.8 & 7.0 & \checkmark & 0 & 36.7 & 43.5 \\
RanPAC           & 71.2 & 4.9 & \ding{55} & 0 & 879.5 & 2.6 \\
NCM              & 38.7 & 1.0 & \ding{55} & 0 & 19.2 & 0.5 \\
FeCAM (ridge)    & 43.0 & 1.5 & \ding{55} & 0 & 25.4 & 582.3 \\
FeCAM (orig.)    & 71.8 & 2.0 & \ding{55} & 0 & 25.4 & 1.2 \\
Deep SLDA & 70.5 & 5.6 & \ding{55} & 0 & 25.4 & 5.9 \\
KLDA & 76.3 & 2.4 & \ding{55} & 0 & 194.8 & 57.7 \\
\rowcolor{gray!20} ProtoCIL & 80.0 & 1.0 & \ding{55} & 0 & 557.5 & 212.8 \\
\bottomrule
\end{tabular}
\end{minipage}\hfill
\begin{minipage}[t]{0.51\textwidth}
\centering
\caption{Sensitivity to the variance threshold $\tau$ in the $r_\tau$ computation. We report average accuracy (\%) as mean $\pm$ standard deviation over three seeds.}
\label{tab:sensitivity}
\vspace{2pt}
\small
\setlength{\tabcolsep}{3.5pt}
\renewcommand{\arraystretch}{1.08}
\resizebox{\linewidth}{!}{%
\begin{tabular}{l | ccc | ccc}
\toprule
& \multicolumn{3}{c}{\textbf{Enzyme Reaction}} & \multicolumn{3}{c}{\textbf{EC Number}} \\
\cmidrule(lr){2-4} \cmidrule(lr){5-7}
\textbf{Encoder} & $\tau{=}90$ & $\tau{=}95$ & $\tau{=}99$ & $\tau{=}90$ & $\tau{=}95$ & $\tau{=}99$ \\
\midrule
ESM2 650M  & 81.5\tiny{$\pm$0.8} & \textbf{81.8}\tiny{$\pm$1.3} & \textbf{81.8}\tiny{$\pm$0.8} & 79.9\tiny{$\pm$0.1} & 80.0\tiny{$\pm$0.2} & \textbf{80.4}\tiny{$\pm$0.7} \\
ESM2 150M  & \textbf{78.6}\tiny{$\pm$0.4} & 78.2\tiny{$\pm$0.6} & 78.0\tiny{$\pm$0.8} & 76.6\tiny{$\pm$0.1} & \textbf{76.9}\tiny{$\pm$0.2} & 76.6\tiny{$\pm$0.6} \\
SaProt     & 77.9\tiny{$\pm$1.6} & 78.9\tiny{$\pm$0.5} & \textbf{79.1}\tiny{$\pm$0.5} & 77.7\tiny{$\pm$0.5} & 77.8\tiny{$\pm$0.5} & \textbf{79.0}\tiny{$\pm$0.9} \\
ProtBert   & 71.9\tiny{$\pm$1.4} & 72.4\tiny{$\pm$1.8} & \textbf{72.7}\tiny{$\pm$0.2} & \textbf{72.8}\tiny{$\pm$1.7} & \textbf{72.8}\tiny{$\pm$1.7} & \textbf{72.8}\tiny{$\pm$1.6} \\
GearNet    & \textbf{63.0}\tiny{$\pm$0.0} & \textbf{63.0}\tiny{$\pm$0.0} & \textbf{63.0}\tiny{$\pm$0.0} & \textbf{57.0}\tiny{$\pm$0.0} & \textbf{57.0}\tiny{$\pm$0.0} & \textbf{57.0}\tiny{$\pm$0.0} \\
\midrule
\textit{Avg} & 74.6 & \textit{\textbf{74.9}} & \textit{\textbf{74.9}} & 72.8 & 72.9 & \textit{\textbf{73.2}} \\
\bottomrule
\end{tabular}}
\end{minipage}
\end{table}

\paragraph{Sensitivity to variance threshold.} Table~\ref{tab:sensitivity} reports the effect of varying the variance threshold $\tau$ used to compute the intrinsic rank $r_\tau$ in the group budget formula. All non-GearNet encoders show less than 1.5\% variation across thresholds on both datasets. GearNet remains at $G{=}1$ across all thresholds on both datasets, producing identical results. 
Likewise, as shown in Table~\ref{tab:alpha_sensitivity} in the appendix, replacing the shrinkage threshold $\alpha<1/2$ in the group budget with the stricter $\alpha<1/3$ or $\alpha<1/4$ changes average accuracy by at most 0.3\%, indicating that $1/2$ is not a sensitive choice.

\paragraph{Module Ablation Analysis.}
Table~\ref{tab:ablation} ablates ProtoCIL components across five encoders and two datasets. The Global pooled row uses a single covariance shared by all classes under the same shrinkage and classifier, serving as the global pooled covariance baseline. Adaptive grouping improves over it by 2.3\% on Enzyme Reaction and 1.5\% on EC Number. Shrinkage is the most critical component, as removing it reduces average accuracy by 15.4\% and 7.9\%. Log-det normalization gives smaller gains.
ProtoCIL also adapts to encoder geometry, as shown in Figure~\ref{fig:appendix_prototype_groups_ecnumber} of Appendix D. For GearNet with $d{=}3072$, the budget keeps a single group, avoiding unreliable multi-group estimation under limited samples, while for the other encoders grouping improves accuracy in 6 settings without manual tuning.

\begin{table*}[t]
\centering
\caption{Ablation of ProtoCIL components. Avg Acc (\%) is mean $\pm$ std over 3 seeds. G, S, and L denote adaptive grouping, Ledoit--Wolf shrinkage, and log-det normalization. Global pooled uses a single covariance shared by all classes ($G{=}1$), serving as the global pooled covariance baseline; $G{=}C$ uses class-wise diagonal covariance.}
\label{tab:ablation}
\vspace{2pt}
\small
\setlength{\tabcolsep}{3pt}
\resizebox{\textwidth}{!}{%
\begin{tabular}{l ccc | cccccc | cccccc}
\toprule
& & & & \multicolumn{6}{c}{\textbf{Enzyme Reaction (348 classes)}} & \multicolumn{6}{c}{\textbf{EC Number (3,932 classes)}} \\
\cmidrule(lr){5-10} \cmidrule(lr){11-16}
& & & & ESM2 & ESM2 & GearNet & & & & ESM2 & ESM2 & GearNet & & & \\
\textbf{Config} & \textbf{G} & \textbf{S} & \textbf{L} & 650M & 150M & Edge & SaProt & ProtBert & Avg & 650M & 150M & Edge & SaProt & ProtBert & Avg \\
\midrule
\rowcolor{gray!20}
Full
& \cmark & \cmark & \cmark
& \textbf{81.8}\tiny{$\pm$1.3} & \textbf{78.2}\tiny{$\pm$0.6} & \textbf{63.0}\tiny{$\pm$0.0} & \textbf{78.9}\tiny{$\pm$0.5} & 72.4\tiny{$\pm$1.8} & \textbf{74.9}
& \textbf{80.0}\tiny{$\pm$0.2} & \textbf{76.9}\tiny{$\pm$0.2} & \textbf{57.0}\tiny{$\pm$0.0} & \textbf{77.8}\tiny{$\pm$0.5} & 72.8\tiny{$\pm$1.7} & \textbf{72.9} \\
Global pooled
& \xmark & \cmark & \cmark
& 78.9\tiny{$\pm$0.0} & 70.8\tiny{$\pm$0.0} & \textbf{63.0}\tiny{$\pm$0.0} & 77.1\tiny{$\pm$0.0} & \textbf{73.4}\tiny{$\pm$0.0} & 72.6
& 77.2\tiny{$\pm$0.0} & 73.1\tiny{$\pm$0.0} & \textbf{57.0}\tiny{$\pm$0.0} & 77.1\tiny{$\pm$0.0} & \textbf{72.9}\tiny{$\pm$0.0} & 71.4 \\
w/o Shrink
& \cmark & \xmark & \cmark
& 70.1\tiny{$\pm$0.9} & 66.7\tiny{$\pm$0.9} & 32.4\tiny{$\pm$1.5} & 69.9\tiny{$\pm$1.3} & 58.2\tiny{$\pm$1.0} & 59.5
& 78.1\tiny{$\pm$0.3} & 74.3\tiny{$\pm$0.2} & 34.6\tiny{$\pm$1.5} & 72.0\tiny{$\pm$0.3} & 65.8\tiny{$\pm$0.5} & 65.0 \\
w/o LogDet
& \cmark & \cmark & \xmark
& 78.6\tiny{$\pm$2.0} & 73.4\tiny{$\pm$1.1} & \textbf{63.0}\tiny{$\pm$0.6} & 78.0\tiny{$\pm$1.1} & 67.9\tiny{$\pm$5.7} & 72.2
& 78.9\tiny{$\pm$0.4} & 74.3\tiny{$\pm$0.9} & 49.6\tiny{$\pm$5.4} & 77.5\tiny{$\pm$0.9} & 71.5\tiny{$\pm$2.8} & 70.3 \\
$G{=}C$
& \xmark & \xmark & \xmark
& 22.9\tiny{$\pm$0.0} & 18.3\tiny{$\pm$0.0} & 18.2\tiny{$\pm$0.0} & 36.5\tiny{$\pm$0.0} & 14.0\tiny{$\pm$0.0} & 22.0
& 48.6\tiny{$\pm$0.0} & 42.9\tiny{$\pm$0.0} & 20.9\tiny{$\pm$0.0} & 39.5\tiny{$\pm$0.0} & 31.6\tiny{$\pm$0.0} & 36.7 \\
\bottomrule
\end{tabular}
}
\end{table*}

\begin{table}[t]
\centering
\begin{minipage}[t]{0.54\textwidth}
\centering
\caption{Protocol sanity check under alternative phase constructions}
\label{tab:protocol_sanity}
\vspace{2pt}
\resizebox{\linewidth}{!}{%
\begin{tabular}{l | ccc | ccc}
\toprule
& \multicolumn{3}{c}{\textbf{Enzyme Reaction}}
& \multicolumn{3}{c}{\textbf{EC Number}} \\
\cmidrule(lr){2-4} \cmidrule(lr){5-7}
\textbf{Protocol}
& \textbf{Acc} $\uparrow$ & \textbf{Fgt} $\downarrow$ & \textbf{Plast} $\uparrow$
& \textbf{Acc} $\uparrow$ & \textbf{Fgt} $\downarrow$ & \textbf{Plast} $\uparrow$ \\
\midrule
Random classes
& 72.7\tiny{$\pm$7.6} & 4.7\tiny{$\pm$0.7} & 76.6\tiny{$\pm$7.9}
& 71.5\tiny{$\pm$10.0} & 2.1\tiny{$\pm$0.3} & 73.2\tiny{$\pm$9.8} \\
Finer-EC buckets
& 72.7\tiny{$\pm$6.8} & 4.5\tiny{$\pm$0.5} & 76.4\tiny{$\pm$6.9}
& 71.1\tiny{$\pm$12.0} & 3.5\tiny{$\pm$1.7} & 74.0\tiny{$\pm$10.6} \\
Mixed hierarchy
& 71.0\tiny{$\pm$8.3} & 5.2\tiny{$\pm$1.2} & 75.3\tiny{$\pm$7.3}
& 72.6\tiny{$\pm$10.3} & 2.0\tiny{$\pm$0.2} & 74.2\tiny{$\pm$10.2} \\
Temporal
& 72.5\tiny{$\pm$6.8} & 5.4\tiny{$\pm$0.8} & 77.0\tiny{$\pm$7.0}
& 72.9\tiny{$\pm$10.2} & 2.9\tiny{$\pm$0.7} & 75.3\tiny{$\pm$10.2} \\
EC-first (main)
& 74.9\tiny{$\pm$7.5} & 4.3\tiny{$\pm$1.3} & 78.2\tiny{$\pm$6.6}
& 72.9\tiny{$\pm$9.3} & 2.6\tiny{$\pm$0.8} & 75.1\tiny{$\pm$8.8} \\
\bottomrule
\end{tabular}
}
\end{minipage}\hfill
\begin{minipage}[t]{0.44\textwidth}
\centering
\caption{Grouping strategy ablation averaged over five frozen encoders}
\label{tab:grouping_strategy}
\vspace{2pt}
\resizebox{\linewidth}{!}{%
\begin{tabular}{l | cc | cc}
\toprule
& \multicolumn{2}{c}{\textbf{Enzyme Reaction}}
& \multicolumn{2}{c}{\textbf{EC Number}} \\
\cmidrule(lr){2-3} \cmidrule(lr){4-5}
\textbf{Strategy}
& \textbf{Acc} $\uparrow$ & \textbf{Fgt} $\downarrow$
& \textbf{Acc} $\uparrow$ & \textbf{Fgt} $\downarrow$ \\
\midrule
EC hierarchy
& 72.6\tiny{$\pm$6.2} & 5.2\tiny{$\pm$0.8}
& 71.4\tiny{$\pm$8.3} & 3.7\tiny{$\pm$0.2} \\
K-means
& 69.5\tiny{$\pm$14.5} & 7.1\tiny{$\pm$6.4}
& 65.1\tiny{$\pm$19.3} & 5.4\tiny{$\pm$4.5} \\
Random
& 70.1\tiny{$\pm$16.2} & 8.1\tiny{$\pm$8.0}
& 66.0\tiny{$\pm$20.5} & 5.9\tiny{$\pm$5.4} \\
\rowcolor{gray!20}
Validated
& \textbf{74.9}\tiny{$\pm$7.5} & \textbf{4.3}\tiny{$\pm$1.3}
& \textbf{72.9}\tiny{$\pm$9.3} & \textbf{2.6}\tiny{$\pm$0.8} \\
\bottomrule
\end{tabular}
}
\end{minipage}
\end{table}

\paragraph{Robustness to Phase Construction.} Table~\ref{tab:protocol_sanity} evaluates ProtoCIL under alternative phase construction protocols beyond the main EC-first-digit setting. The random-class protocol assigns classes to phases while preserving phase sizes, the finer-EC protocol builds phases from finer EC-prefix buckets, and the mixed-hierarchy protocol mixes classes from different top-level EC groups within each phase. We further construct phases chronologically by the year each EC number was introduced~\citep{mcdonald2009explorenz}, simulating the real growth of the enzyme label space. ProtoCIL shows nearly unchanged performance on EC Number and remains strong on Enzyme Reaction, indicating robustness across phase constructions. Under the temporal protocol (Table~\ref{tab:temporal} in Appendix D), ProtoCIL achieves the highest accuracy for every encoder on both datasets. Per-encoder results are reported in Table~\ref{tab:protocol_sanity_full} of Appendix D.

\paragraph{Grouping Strategy Analysis.}
Table~\ref{tab:grouping_strategy} compares four grouping strategies under the same group-count budget. EC hierarchy groups classes by enzyme taxonomy, K-means clusters class prototypes, and Random serves as a non-structural control. Validated grouping, used by ProtoCIL, accepts a split only when it improves held-out accuracy. It performs best on both datasets, suggesting that covariance groups are better selected by validation than by fixed hierarchy or unsupervised clustering. K-means and Random use the same target group count as ProtoCIL. They come close to it on the two ESM2 encoders but lose up to 27\% on GearNet, where validation keeps a single group, so the gain comes from deciding how many groups each encoder needs. EC hierarchy splits are all rejected on the held-out set, so it ends with a single group. Per-encoder results are reported in Table~\ref{tab:grouping_strategy_full} of Appendix D.

%% file: sec/6_conclusion.tex
\section{Conclusion}

We introduce ProtoCIL, a class-incremental framework for protein function prediction over frozen pretrained representations. Our benchmark shows that vision-oriented CIL methods struggle across heterogeneous protein encoders and evolving enzyme label spaces. ProtoCIL addresses this gap with prototype classification and group-wise covariance estimation whose number of groups adapts to each encoder, balancing shared statistical stability with class-specific geometry. Across two datasets and five encoders, ProtoCIL improves retained accuracy and reduces forgetting without backpropagation or per-encoder tuning.

%% file: sec/7_statement.tex
\subsection*{AI use statement}

Generative AI tools were used during manuscript preparation for language editing, LaTeX formatting, and assistance with code generation, review, and debugging. All AI-assisted text and code were reviewed by the authors, and all reported experimental results were independently verified against the executed code and saved outputs. Generative AI was not used to generate experimental data or to determine reported numerical results. The authors take full responsibility for the final content of this work, including all text, claims, analyses, and artifacts produced with the aid of generative AI.

\subsection*{Ethics statement}

This work uses previously published and publicly available protein function datasets and does not involve new human-subject recruitment, animal experiments, or biological sample collection. Data-release practices associated with the original datasets are described in their respective source publications. This study introduces a computational prediction framework and does not generate new biological interventions or experimental samples.

\subsection*{Reproducibility statement}

We provide the methodological derivations, detailed dataset construction, preprocessing, evaluation metrics, baseline configurations, implementation details, and additional robustness analyses in the appendix. All experiments use fixed random seeds and are reported over three seeds. The datasets used in this study are publicly available through their original publications. Code and scripts required to reproduce the experiments will be made publicly available.

%% file: sec/appendix.tex
\appendix
\onecolumn

\section*{Appendix A: Additional Related Work}
\label{app:related_work}

\paragraph{Protein representation learning and function prediction.}
Protein representation learning has moved from task-specific supervised models toward general-purpose pretrained encoders for downstream protein prediction. TAPE introduced a standardized benchmark for evaluating protein transfer learning across sequence-level and residue-level tasks~\citep{rao2019tape}. Rives et al. showed that large-scale unsupervised protein language models can encode structural and functional signals from protein sequences alone~\citep{rives2021biological}, while ESM2 further scaled protein language modeling and enabled accurate structure-informed prediction from sequence representations~\citep{lin2023evolutionary}. ProtTrans similarly demonstrated that transformer-based language models trained on large protein corpora provide transferable representations for diverse biological tasks~\citep{elnaggar2022prottrans}. Beyond sequence-only encoders, GearNet learns protein representations via geometric structure pretraining on residue-level graphs~\citep{zhang2023protein}, SaProt incorporates structure information through a structure-aware vocabulary~\citep{su2024saprot}, and PST injects structural knowledge into protein language models~\citep{chen2024pst}.

Despite these advances, pretrained protein representations are typically evaluated under static annotation settings, where downstream models assume a fixed label space and do not account for distribution shifts induced by evolving protein functional annotations.

\paragraph{Protein annotation learning under evolving label space.}
Protein function annotation can be viewed as prediction over large and evolving functional label spaces such as EC numbers. Prior work has advanced static protein annotation from several directions, including contrastive annotation learning~\citep{yu2023enzyme}, structure-based prediction from 3D protein conformations~\citep{hermosilla2021intrinsic}, and models incorporating contact maps, domain-guided priors, or fine-tuned protein language models~\citep{yang2024cleancontact, wang2025dpfunc, schmirler2024finetuning}. These studies improve protein annotation under fixed-label settings, but they do not explicitly address the sequential emergence of new functional categories or its effect on representation geometry and decision boundaries.

\paragraph{Class-incremental learning with pretrained encoders and prototype methods.}
Class-incremental learning aims to learn new classes sequentially while preserving performance on previously learned ones~\citep{masana2022class}. Classical methods mitigate forgetting via regularization, replay, or exemplar-based learning, including EWC~\citep{kirkpatrick2017overcoming}, iCaRL~\citep{rebuffi2017icarl}, A-GEM~\citep{chaudhry2019tiny}, and DER++~\citep{buzzega2020dark}. These approaches are effective in standard settings but often rely on trainable backbones or exemplar memory.

Recent work extends CIL to pretrained representations, where the main challenge shifts from representation learning to adaptation over frozen features~\citep{gao2026medcrp}. Prompt-based methods such as DualPrompt and CODA-Prompt adapt pretrained vision models via task-specific prompts~\citep{wang2022dualprompt, smith2023coda}, while SLCA, RanPAC, EASE, and MOS explore classifier alignment, random projection, and ensemble-based adaptation strategies~\citep{zhang2023slca, mcdonnell2023ranpac, wang2024ease, sun2025mos}. These results indicate that pretrained representations fundamentally reshape the design space of incremental learning.

Prototype-based classifiers provide a simple mechanism for incremental learning by representing each class with feature statistics, enabling new classes to be added without retraining the encoder~\citep{mensink2013distance}. However, in high-dimensional protein embedding spaces, reliable estimation of class statistics is challenging: class-wise covariance estimates are unstable under limited samples, while global covariance fails to capture heterogeneity across functional classes. Shrinkage estimators such as Ledoit--Wolf and OAS improve robustness in high-dimensional regimes~\citep{ledoit2004well, chen2010shrinkage}, and PCA-based intrinsic dimensionality provides a principled way to characterize effective feature rank~\citep{jolliffe2002principal}.

Existing work is largely divided between static protein annotation learning and class-incremental learning in vision-based pretrained settings. This leaves open the problem of class-incremental learning over frozen protein representations under evolving functional label spaces and heterogeneous embedding geometry.

\newpage
\section*{Appendix B: Benchmark Details}
\label{app:data_pipeline}

\subsection*{B.1 Datasets and Preprocessing}
\label{app:datasets}

Table~\ref{tab:app_datasets} summarizes the two datasets and preprocessing steps used in our benchmark. Both datasets are converted to a unified format where each sample contains an amino acid sequence, a functional label, and, when available, a path to a protein structure file. For Enzyme Reaction, multi-label EC vectors are converted to single labels via argmax. These data are the EC dataset of \citet{gligorijevic2021structure}, loaded with the TorchDrug EnzymeCommission loader~\citep{zhu2022torchdrug} at its default 95\% test identity cutoff. The loader keeps 15{,}129 of 15{,}550 training chains and 1{,}855 of 1{,}919 test chains, and we remove one further chain without a 3Di token sequence. Keeping one label per protein reduces the 538 EC terms to 348 labels, of which 193 are full fourth-level EC numbers and 155 are third-level numbers. For EC Number, the first annotation is retained for multiply annotated proteins, and every class is a full fourth-level EC number. AlphaFold v4 predicted structures are downloaded for EC Number, while Enzyme Reaction structures are distributed with the TorchDrug download. Samples without matched structures are excluded from structure-dependent encoders (GearNet-Edge and SaProt) but retained for sequence-only encoders. All PDB files are processed with Foldseek~\citep{van2024fast} to generate per-residue 3Di structural tokens required by SaProt.

\begin{table*}[h]
\centering
\caption{Dataset statistics and preprocessing. Counts report the final cached sequence-encoder splits used in the benchmark; structure-dependent encoders may exclude samples without matched structures.}
\label{tab:app_datasets}
\vspace{2pt}
\small
\begin{tabularx}{\textwidth}{@{}lcccccX@{}}
\toprule
Dataset & Classes & Train & Test & Train/class & Phases & \multicolumn{1}{l}{Preprocessing} \\
\midrule
Enzyme Reaction & 348 & 15{,}128 & 1{,}855 & $\sim$43 & 7 & \raggedright Multi-label EC vectors converted to single labels via argmax \tabularnewline
EC Number & 3{,}932 & 64{,}161 & 8{,}106 & $\sim$16 & 7 & \raggedright First EC annotation retained; AlphaFold v4 structures downloaded \tabularnewline
\bottomrule
\end{tabularx}
\end{table*}

\subsection*{B.2 Encoders and Embedding Extraction}
\label{app:encoder_extraction}

Table~\ref{tab:app_encoders} lists the five frozen encoders and their extraction details. Each encoder is applied once per protein, and the resulting embeddings are cached and reused across all CIL methods. ESM2 models use mean pooling over non-special token representations, while ProtBert and SaProt use attention-weighted mean pooling. SaProt~\citep{su2024saprot} pairs each amino acid with its Foldseek 3Di structural token; proteins without matched 3Di sequences are excluded. GearNet-Edge~\citep{zhang2023protein} constructs multi-relational residue graphs from 3D coordinates and applies L2 normalization to prevent magnitude differences from dominating distance computations. Sequences exceeding encoder-specific length limits are truncated.

\begin{table*}[h]
\centering
\caption{Frozen encoders and embedding extraction details.}
\label{tab:app_encoders}
\vspace{2pt}
\small
\setlength{\tabcolsep}{4pt}
\begin{tabularx}{\textwidth}{@{}ll>{\raggedright\arraybackslash}Xcl@{}}
\toprule
Encoder & Type & Input & Dim. & Pooling \\
\midrule
ESM2-650M~\citep{lin2023evolutionary} & Sequence PLM & AA sequence (max 1022 residues) & 1280 & Mean pool, final layer \\
ESM2-150M~\citep{lin2023evolutionary} & Sequence PLM & AA sequence & 640 & Mean pool, final layer \\
ProtBert~\citep{elnaggar2022prottrans} & Sequence PLM & Space-separated AA (max 1024 tokens) & 1024 & Attention-weighted mean \\
SaProt~\citep{su2024saprot} & Seq.+Struct. & AA + 3Di tokens (max 350 residues) & 1280 & Attention-weighted mean \\
GearNet-Edge~\citep{zhang2023protein} & Structure GNN & Residue graph from 3D coords & 3072 & Node mean; L2 norm. \\
\bottomrule
\end{tabularx}
\end{table*}

\subsection*{B.3 CIL Protocol}
\label{app:cil_protocol}

For both datasets, our main protocol partitions classes into seven phases by EC first digit, where each top-level category (oxidoreductases, transferases, hydrolases, lyases, isomerases, ligases, translocases) constitutes one phase. This serves as the main biologically structured phase construction. To test robustness beyond this setting, we also evaluate four alternative phase construction protocols. The random-class protocol randomly assigns classes to phases while preserving the phase sizes of the main protocol. The finer-EC protocol first groups classes by finer EC-prefix buckets and then assembles phases from these buckets. The mixed-hierarchy protocol constructs phases by mixing classes from different top-level EC groups, reducing the alignment between phase boundaries and enzyme taxonomy. The temporal protocol orders classes by the year their EC number was created in the IUBMB enzyme list~\citep{mcdonald2009explorenz} and splits them chronologically into seven phases with equal numbers of classes. A renumbered EC number is placed at the year its enzyme was first listed. Classes created in the same year are ordered at random per seed, and the few classes without a creation year (21 on EC Number and 1 on Enzyme Reaction) are placed in the last phase. All methods use exactly the same temporal phases.

For each protocol except the temporal one, phase order is shuffled per random seed using a deterministic permutation, and all methods within the same seed observe the same order. 
At each phase, MLP-based methods optimize a fixed global classifier head on the new-phase embeddings, with replay buffer access where applicable, while prototype-based and projection-based methods compute class statistics or solve closed-form classifiers directly over the observed classes. After each phase, accuracy is evaluated on test samples from all observed phases.
All results are averaged over three random seeds (0, 7, 42) with standard deviations reported.

\subsection*{B.4 Baselines and Hyperparameters}
\label{app:hyperparams}

Table~\ref{tab:app_baselines} lists the baseline methods and configurations. All MLP-based methods use a two-layer classifier with hidden dimension 1024, trained with Adam (learning rate $10^{-3}$) for 100 epochs per phase. Replay, iCaRL, DER++, and RER use a 2{,}000-sample reservoir buffer. DER++ uses $\alpha{=}0.5$ and $\beta{=}0.5$, and EWC uses a Fisher penalty weight of $\lambda{=}2000$. FeCAM (ridge) uses a global shared covariance with ridge regularization ($\lambda{=}10^{-4}$), and FeCAM (orig.) follows the original configuration with $\gamma_1{=}\gamma_2{=}1$. RanPAC uses a fixed Gaussian random projection with $D{=}12800$ and ridge parameter $\lambda{=}1.0$. Deep SLDA follows the original version with a plastic covariance. Class means and one shared covariance are initialized on the first phase as in the original code, then updated one sample at a time, and prediction uses $(1-\epsilon)\Sigma+\epsilon I$ with $\epsilon{=}10^{-4}$. The LDA head of \citet{panos2023first} also uses class means and one shared covariance, so Deep SLDA represents this family. KLDA follows the original paper with $D{=}5000$ random Fourier features of an RBF kernel, class means and one shared covariance in feature space, and its pseudo-inverse without shrinkage. The original paper selects the bandwidth per backbone, and we set it by the median heuristic on first-phase training data, which needs no tuning. EASE trains a low-rank adapter (rank 256) per phase with the same learning rate and epoch count as MLP-based methods. All hyperparameters are fixed across every encoder-dataset configuration, and results with per-encoder tuning are reported in Appendix D.

\begin{table*}[t]
\centering
\caption{Baseline CIL methods and configurations.}
\label{tab:app_baselines}
\small
\resizebox{\textwidth}{!}{%
\begin{tabular}{@{}llll@{}}
\toprule
Method & Strategy & Core Mechanism & Key Hyperparameters \\
\midrule
Naive & Lower bound & Train on new phase only & Hidden=1024, lr=$10^{-3}$, 100 epochs \\
Joint MLP & Joint reference & Retrain on all data & Same as Naive \\
EWC~\citep{kirkpatrick2017overcoming} & Regularization & Fisher-weighted L2 penalty & $\lambda{=}2000$ \\
Replay~\citep{chaudhry2019tiny} & Replay & Fixed-size reservoir buffer & Buffer=2{,}000 \\
iCaRL~\citep{rebuffi2017icarl} & Replay + Distillation & Exemplar replay + distillation & Buffer=2{,}000 \\
DER++~\citep{buzzega2020dark} & Replay + Distillation & Logit replay + label replay & Buffer=2{,}000, $\alpha{=}0.5$, $\beta{=}0.5$ \\
RER~\citep{lin2024rer} & Adaptive replay & Gradient-cosine adaptive $\alpha$ & Buffer=2{,}000 \\
RanPAC~\citep{mcdonnell2023ranpac} & Projection & Random projection + ridge regression & $D{=}12800$, $\lambda{=}1.0$ \\
EASE~\citep{wang2024ease} & Subspace & Learned per-task adapter + prototypes & Rank=256, lr=$10^{-3}$, 100 epochs \\
NCM~\citep{mensink2013distance} & Prototype & Euclidean nearest class mean & None \\
FeCAM (ridge)~\citep{goswami2024fecam} & Prototype & Shared Mahalanobis distance & Ridge $\lambda{=}10^{-4}$ \\
FeCAM (orig.)~\citep{goswami2024fecam} & Prototype & Tukey transform + shrinkage + normalization & $\gamma_1{=}\gamma_2{=}1$ \\
Deep SLDA~\citep{hayes2020lifelong} & Prototype & Streaming class means + shared covariance (LDA) & $\epsilon{=}10^{-4}$ \\
KLDA~\citep{momeni2025continual} & Kernel prototype & Random Fourier features + LDA & $D{=}5000$, median-heuristic bandwidth \\
\bottomrule
\end{tabular}
}
\end{table*}

\subsection*{B.5 Sequence Similarity Across Phases}
\label{app:seqsim}

To assess whether proteins from different phases are closely related, we perform an all-versus-all sequence search over all proteins of each dataset with MMseqs2~\citep{steinegger2017mmseqs2} (E-value $10^{-3}$) and record, for each protein, its maximum sequence identity to any other protein in a different phase and in the same phase. Table~\ref{tab:seqsim} shows that high-identity pairs almost exclusively occur within the same phase, so each phase introduces proteins that are largely distinct in sequence from those of other phases.

\begin{table}[h]
\centering
\caption{Fraction of proteins (\%) whose maximum sequence identity to a protein from a different phase or from the same phase exceeds a given threshold.}
\label{tab:seqsim}
\small
\begin{tabular}{l | cc | cc}
\toprule
& \multicolumn{2}{c|}{\textbf{Enzyme Reaction}} & \multicolumn{2}{c}{\textbf{EC Number}} \\
\textbf{Identity} & Other phases & Same phase & Other phases & Same phase \\
\midrule
$\geq 30\%$ & 14.0 & 86.0 & 15.0 & 99.8 \\
$\geq 50\%$ & 2.9 & 57.4 & 1.4 & 86.5 \\
$\geq 70\%$ & 1.3 & 36.6 & 0.0 & 24.0 \\
$\geq 90\%$ & 0.8 & 21.0 & 0.0 & 22.1 \\
\bottomrule
\end{tabular}
\end{table}

\newpage
\section*{Appendix C: Derivation of the Group Count Formula}
\label{app:derivation}

We present a self-contained derivation of the principled grouping formula used in ProtoCIL.
The derivation proceeds in five stages:
Stage~1 establishes a diagnostic for covariance quality;
Stage~2 expands the shrinkage intensity as a function of sample size;
Stage~3 converts the diagnostic into a sample requirement;
Stage~4 solves for the number of groups $G$;
Stage~5 addresses rank-deficiency and adaptive splitting.

\subsection*{C.1 Stage 1: A Diagnostic for Covariance Quality}
\label{subsec:diagnostic}

\textbf{Setup.}
ProtoCIL partitions $C$ classes into $G$ groups and estimates a pooled covariance matrix $\hat{\boldsymbol{\Sigma}}_g \in \mathbb{R}^{d \times d}$ per group $g$.
Each group contains $N_g$ samples drawn from its constituent classes.
To classify via the Mahalanobis distance, we need $\hat{\boldsymbol{\Sigma}}_g$ to faithfully reflect the true within-group covariance $\boldsymbol{\Sigma}_g$.
The question is: \emph{how large must $N_g$ be for this estimate to be reliable?}

\textbf{The Ledoit--Wolf estimator.}
When $N_g$ is not much larger than $d$, the sample covariance $\hat{\mathbf{S}} = \frac{1}{N_g - 1}\sum_{i=1}^{N_g}(\mathbf{x}_i - \bar{\mathbf{x}})(\mathbf{x}_i - \bar{\mathbf{x}})^\top$ is noisy or singular.
(We write $\hat{\mathbf{S}}$ for the normalized sample covariance; this corresponds to $\mathbf{S}/(N_g - 1)$ where $\mathbf{S}$ is the scatter matrix in the main text.)
The Ledoit--Wolf (LW) shrinkage estimator \citep{ledoit2004well} regularizes it by mixing with an isotropic target:
\begin{equation}
    \hat{\boldsymbol{\Sigma}} \;=\; (1-\alpha)\,\hat{\mathbf{S}} \;+\; \alpha\,\frac{\mathrm{tr}(\hat{\mathbf{S}})}{d}\,\mathbf{I},
    \tag{C1}\label{eq:C1}
\end{equation}
where the shrinkage intensity $\alpha \in [0,1]$ is determined analytically from the data.
Intuitively, $\alpha$ interpolates between two extremes:
\begin{itemize}
    \item $\alpha \to 0$: the estimate reduces to the sample covariance $\hat{\mathbf{S}}$, preserving all directional information but suffering from estimation noise.
    \item $\alpha \to 1$: the estimate collapses to a scaled identity $\frac{\mathrm{tr}(\hat{\mathbf{S}})}{d}\mathbf{I}$, which is maximally stable but erases all directional structure.
\end{itemize}

\textbf{Choosing the threshold.}
For the Mahalanobis classifier, directional structure is essential: the covariance must encode which directions carry large vs.\ small variance.
If $\alpha \geq 1/2$, the isotropic target dominates and the sample covariance contributes at most half the weight, meaning directional information is no longer the primary signal.
We therefore require:
\begin{equation}
    \alpha \;<\; \tfrac{1}{2}.
    \tag{C2}\label{eq:C2}
\end{equation}
This is a natural midpoint criterion: the sample covariance must carry \emph{strictly more} weight than the isotropic regularizer.
The choice of $1/2$ as the threshold is the unique point at which neither component dominates, and any stricter threshold (e.g., $\alpha < 1/3$) would impose unnecessarily large sample requirements without qualitative benefit.

\subsection*{C.2 Stage 2: Expanding $\alpha$ as a Function of $N_g$}
\label{subsec:alpha_expansion}

\textbf{The OAS formula.}
To convert the condition~\eqref{eq:C2} into a concrete requirement on $N_g$, we need an explicit expression for $\alpha$ in terms of $N_g$ and properties of the true covariance $\boldsymbol{\Sigma}$.
The Oracle Approximating Shrinkage (OAS) estimator \citep{chen2010shrinkage} provides:
\begin{equation}
    \alpha^* \;=\; \frac{\left(1 - \frac{2}{d}\right)\mathrm{tr}(\boldsymbol{\Sigma}^2) + \mathrm{tr}^2(\boldsymbol{\Sigma})}{\left(N_g + 1 - \frac{2}{d}\right)\!\left(\mathrm{tr}(\boldsymbol{\Sigma}^2) - \frac{\mathrm{tr}^2(\boldsymbol{\Sigma})}{d}\right)}.
    \tag{C3}\label{eq:C3}
\end{equation}

\textbf{Spectral structure of protein embeddings.}
Let $\lambda_1 \geq \lambda_2 \geq \cdots \geq \lambda_d \geq 0$ be the eigenvalues of $\boldsymbol{\Sigma}$.
Protein embeddings produced by pre-trained encoders (ESM-2, GearNet, SaProt, etc.) are known to concentrate their variance on a low-dimensional subspace.
That is, there exists an effective dimension $d_\mathrm{eff} \ll d$ such that $\lambda_i \approx 0$ for all $i > d_\mathrm{eff}$.
Under this structure:
\begin{align}
    \mathrm{tr}(\boldsymbol{\Sigma}^2) &= \sum_{i=1}^{d} \lambda_i^2 \;\approx\; \sum_{i=1}^{d_\mathrm{eff}} \lambda_i^2, \tag{C4a}\label{eq:C4a} \\[4pt]
    \mathrm{tr}(\boldsymbol{\Sigma}) &= \sum_{i=1}^{d} \lambda_i \;\approx\; \sum_{i=1}^{d_\mathrm{eff}} \lambda_i. \tag{C4b}\label{eq:C4b}
\end{align}

\textbf{Uniform eigenvalue approximation.}
To obtain a closed-form relationship between $\alpha^*$ and $N_g$, we introduce a mild simplification: we approximate the $d_\mathrm{eff}$ signal eigenvalues as roughly equal, $\lambda_1 \approx \cdots \approx \lambda_{d_\mathrm{eff}} \equiv \bar{\lambda}$.
Under this assumption:
\begin{align}
    \mathrm{tr}(\boldsymbol{\Sigma}^2) &\approx d_\mathrm{eff}\,\bar{\lambda}^2, \tag{C5a}\label{eq:C5a} \\[4pt]
    \mathrm{tr}^2(\boldsymbol{\Sigma}) &\approx \left(d_\mathrm{eff}\,\bar{\lambda}\right)^2 = d_\mathrm{eff}^2\,\bar{\lambda}^2. \tag{C5b}\label{eq:C5b}
\end{align}
Observe the key relationship between these two quantities:
\begin{equation}
    \mathrm{tr}^2(\boldsymbol{\Sigma}) \;\approx\; d_\mathrm{eff} \cdot \mathrm{tr}(\boldsymbol{\Sigma}^2).
    \tag{C5c}\label{eq:C5c}
\end{equation}

\textbf{Substitution into the OAS formula.}
We now substitute~\eqref{eq:C5a}--\eqref{eq:C5c} into~\eqref{eq:C3}.

\emph{Numerator of~\eqref{eq:C3}:}
\begin{align}
    &\left(1 - \tfrac{2}{d}\right)\mathrm{tr}(\boldsymbol{\Sigma}^2) + \mathrm{tr}^2(\boldsymbol{\Sigma}) \notag\\[4pt]
    &\quad\approx\; \left(1 - \tfrac{2}{d}\right)\mathrm{tr}(\boldsymbol{\Sigma}^2) + d_\mathrm{eff}\cdot\mathrm{tr}(\boldsymbol{\Sigma}^2) \tag{by~\eqref{eq:C5c}} \\[4pt]
    &\quad=\; \mathrm{tr}(\boldsymbol{\Sigma}^2)\left(1 - \tfrac{2}{d} + d_\mathrm{eff}\right) \notag\\[4pt]
    &\quad\approx\; \mathrm{tr}(\boldsymbol{\Sigma}^2)\left(1 + d_\mathrm{eff}\right)
    \tag{C6a}\label{eq:C6a}
\end{align}
where the last step drops the $O(1/d)$ term since $d \gg 1$ (e.g., $d = 640$ for ESM-2-150M, $d = 1280$ for ESM-2-650M).

\emph{Denominator of~\eqref{eq:C3}:}
\begin{align}
    &\left(N_g + 1 - \tfrac{2}{d}\right)\!\left(\mathrm{tr}(\boldsymbol{\Sigma}^2) - \tfrac{\mathrm{tr}^2(\boldsymbol{\Sigma})}{d}\right) \notag\\[4pt]
    &\quad\approx\; (N_g + 1)\!\left(\mathrm{tr}(\boldsymbol{\Sigma}^2) - \tfrac{d_\mathrm{eff}\cdot\mathrm{tr}(\boldsymbol{\Sigma}^2)}{d}\right) \tag{by~\eqref{eq:C5c}, dropping $\tfrac{2}{d}$} \\[4pt]
    &\quad=\; (N_g + 1)\,\mathrm{tr}(\boldsymbol{\Sigma}^2)\!\left(1 - \tfrac{d_\mathrm{eff}}{d}\right).
    \tag{C6b}\label{eq:C6b}
\end{align}
Since $d_\mathrm{eff}$ is smaller than $d$ in our encoder settings, we use $(1 - d_\mathrm{eff}/d) \approx 1$ as a simplifying approximation.

\emph{Combining numerator and denominator:}
\begin{align}
    \alpha^* &\;\approx\; \frac{\mathrm{tr}(\boldsymbol{\Sigma}^2)(1 + d_\mathrm{eff})}{(N_g + 1)\,\mathrm{tr}(\boldsymbol{\Sigma}^2) \cdot 1} \notag\\[6pt]
    &\;=\; \frac{1 + d_\mathrm{eff}}{N_g + 1} \notag\\[6pt]
    &\;\approx\; \frac{d_\mathrm{eff}}{N_g}
    \tag{C7}\label{eq:C7}
\end{align}
where the final step uses $d_\mathrm{eff} \gg 1$ (empirically $d_\mathrm{eff} \geq 9$) so that $1 + d_\mathrm{eff} \approx d_\mathrm{eff}$, and similarly $N_g + 1 \approx N_g$ for groups of meaningful size.

\textbf{Interpretation.}
Equation~\eqref{eq:C7} reveals a clean inverse relationship: the shrinkage intensity is approximately the ratio of effective dimensionality to sample size.
This makes physical sense: more samples relative to the intrinsic dimension means less need for regularization.

\subsection*{C.3 Stage 3: Converting to a Sample Requirement}
\label{subsec:sample_bound}

Substituting~\eqref{eq:C7} into the diagnostic condition~\eqref{eq:C2}:
\begin{equation}
    \frac{d_\mathrm{eff}}{N_g} \;<\; \frac{1}{2}.
    \tag{C8}\label{eq:C8}
\end{equation}
Rearranging:
\begin{equation}
    N_g \;>\; 2\,d_\mathrm{eff}.
    \tag{C9}\label{eq:C9}
\end{equation}
This is our core sample requirement: each group must contain at least $2\,d_\mathrm{eff}$ samples for its pooled covariance to be dominated by data rather than by the isotropic prior.

\textbf{Measuring $d_\mathrm{eff}$ from data.}
The effective dimension $d_\mathrm{eff}$ is not a hyperparameter but an empirical quantity.
We measure it as follows.
Pool all within-class centered embeddings from all currently seen classes into a matrix $\mathbf{X}_\mathrm{centered} \in \mathbb{R}^{N \times d}$ and compute its singular value decomposition, yielding singular values $\sigma_1 \geq \sigma_2 \geq \cdots \geq \sigma_d \geq 0$.
Since the eigenvalues of the empirical covariance are $\lambda_i \propto \sigma_i^2$, we define the effective dimension via a 95\% explained-variance threshold:
\begin{equation}
    r_{95} \;=\; \min\left\{r \;:\; \frac{\sum_{i=1}^{r}\sigma_i^2}{\sum_{j=1}^{d}\sigma_j^2} \;\geq\; 0.95\right\}.
    \tag{C10}\label{eq:C10}
\end{equation}
The choice of 95\% balances two concerns:
a threshold too low (e.g., 80\%) would undercount meaningful dimensions, producing overly many groups with noisy estimates;
a threshold too high (e.g., 99\%) would include noise dimensions, producing overly few groups and losing class-level resolution.

Setting $d_\mathrm{eff} = r_{95}$ and substituting into~\eqref{eq:C9}:
\begin{equation}
    N_g \;>\; 2\,r_{95}.
    \tag{C11}\label{eq:C11}
\end{equation}

\subsection*{C.4 Stage 4: Solving for the Target Group Count $G_{\mathrm{target}}$}
\label{subsec:solve_G}

\textbf{From samples per group to target group count.}
Suppose we partition $C$ classes into $G$ equal-sized groups.
The total number of samples from all seen classes is $N_\mathrm{total} = C\bar{n}$, where $\bar{n}$ is the mean number of samples per class.
Each group then contains:
\begin{equation}
    N_g \;=\; \frac{C\bar{n}}{G}.
    \tag{C12}\label{eq:C12}
\end{equation}
Substituting into~\eqref{eq:C11}:
\begin{equation}
    \frac{C\bar{n}}{G} \;>\; 2\,r_{95}.
    \tag{C13}\label{eq:C13}
\end{equation}
Solving for $G$:
\begin{equation}
    G \;<\; \frac{C\bar{n}}{2\,r_{95}}.
    \tag{C14}\label{eq:C14}
\end{equation}
We use this bound to define a rounded target group count, subject to the natural constraint $G \leq C$ (we cannot have more groups than classes):
\begin{equation}
    \boxed{\;G_{\mathrm{target}} \;=\; \min\!\left(C,\;\left\lfloor \frac{C\,\bar{n}}{2\,r_{95}}\right\rceil\right)\;}
    \tag{C15}\label{eq:C15}
\end{equation}
All quantities ($C$, $\bar{n}$, $r_{95}$) in the group-count formula are computed from data and updated after each phase as new classes arrive, requiring no per-encoder tuning.

The actual number of groups grows incrementally toward $G_{\mathrm{target}}$ via budget-guided validated splits, starting from a single group ($G{=}1$) at the base phase.

\subsection*{C.5 Stage 5: Rank-Deficiency Guard and Adaptive Splitting}
\label{subsec:rank_guard}

The condition $\alpha < 1/2$ (Stage 1) ensures that the sample covariance dominates the isotropic prior.
However, the LW estimator~\eqref{eq:C1} faces a separate, more fundamental constraint from linear algebra that we now formalize.

\begin{lemma}[Null-space degeneracy]
\label{lem:nullspace}
If $N_g < d$, then the regularized covariance $\hat{\boldsymbol{\Sigma}}$ from~\eqref{eq:C1} has at least $d - N_g + 1$ eigenvalues equal to $\alpha\,\mathrm{tr}(\hat{\mathbf{S}})/d$.
These eigenvalues depend only on the global trace and the ambient dimension, not on which classes are assigned to the group.
Consequently, the corresponding eigendirections carry no group-specific discriminative information.
\end{lemma}

\begin{proof}
When $N_g < d$, the sample covariance has $\mathrm{rank}(\hat{\mathbf{S}}) \leq N_g - 1 < d$, so its null space $\mathcal{N} = \{\mathbf{v} : \hat{\mathbf{S}}\,\mathbf{v} = \mathbf{0}\}$ has dimension at least $d - N_g + 1$.
For any $\mathbf{v} \in \mathcal{N}$, substituting into~\eqref{eq:C1}:
\begin{align}
    \hat{\boldsymbol{\Sigma}}\,\mathbf{v}
    &\;=\; (1-\alpha)\,\underbrace{\hat{\mathbf{S}}\,\mathbf{v}}_{=\,\mathbf{0}} \;+\; \alpha\,\frac{\mathrm{tr}(\hat{\mathbf{S}})}{d}\,\mathbf{v} \notag\\[6pt]
    &\;=\; \alpha\,\frac{\mathrm{tr}(\hat{\mathbf{S}})}{d}\,\mathbf{v}.
    \tag{C16}\label{eq:C16}
\end{align}
Thus every null-space vector is an eigenvector of $\hat{\boldsymbol{\Sigma}}$ with eigenvalue $\alpha\,\mathrm{tr}(\hat{\mathbf{S}})/d$.
This eigenvalue is determined entirely by:
(i) the shrinkage intensity $\alpha$, which is a function of the spectral properties of the pooled data;
(ii) $\mathrm{tr}(\hat{\mathbf{S}})$, the total variance of the pooled samples;
(iii) the ambient dimension $d$.

These null-space directions are isotropic within each group and carry no group-specific directional structure beyond a scalar variance level. Therefore, they provide little discriminative benefit over a single shared covariance.
\end{proof}

\textbf{Practical consequence.}
Lemma~\ref{lem:nullspace} imposes the hard constraint $N_g \geq d$, i.e., $C\bar{n}/G_{\mathrm{target}} \geq d$.
If the $G_{\mathrm{target}}$ computed from~\eqref{eq:C15} violates this constraint, we apply the following correction: repeatedly halve $G_{\mathrm{target}}$ (i.e., $G_{\mathrm{target}} \leftarrow \lfloor G_{\mathrm{target}}/2 \rfloor$) until $C\bar{n}/G_{\mathrm{target}} \geq d$, or set $G_{\mathrm{target}} = 1$ as a fallback.
In practice, this correction is rarely triggered because $r_{95} \ll d$ implies the bound from~\eqref{eq:C14} already produces a sufficiently small $G_{\mathrm{target}}$.

\bigskip

\begin{lemma}[Adaptive split threshold]
\label{lem:split}
During the validated split refinement, a group with $k$ classes and approximately $k\bar{n}$ samples is bisected into two children.
For both children to satisfy the covariance quality condition~\eqref{eq:C11}, the parent group must contain at least $M_\mathrm{split}$ classes, where:
\begin{equation}
    M_\mathrm{split} \;=\; 2\,\max\!\left(2,\;\left\lceil\frac{2\,r_{95}}{\bar{n}}\right\rceil\right).
    \tag{C17}\label{eq:C17}
\end{equation}
\end{lemma}

\begin{proof}
Suppose a parent group with $k$ classes is bisected into two children, each receiving approximately $k/2$ classes.
We derive the minimum parent size by reasoning about each child independently.

\emph{Step 1: Covariance quality per child.}
Each child has $k_\mathrm{child} \approx k/2$ classes and $k_\mathrm{child}\,\bar{n}$ samples.
Applying the sample requirement~\eqref{eq:C11} to a single child:
\begin{equation}
    k_\mathrm{child}\,\bar{n} \;>\; 2\,r_{95}
    \quad\Longrightarrow\quad
    k_\mathrm{child} \;\geq\; \left\lceil\frac{2\,r_{95}}{\bar{n}}\right\rceil.
    \tag{C18}\label{eq:C18}
\end{equation}

\emph{Step 2: Minimum group size.}
A covariance estimate from a single class is degenerate (zero within-class scatter for $n=1$, or rank-1 for small $n$).
Each child must therefore contain at least 2 classes:
\begin{equation}
    k_\mathrm{child} \;\geq\; \max\!\left(2,\;\left\lceil\frac{2\,r_{95}}{\bar{n}}\right\rceil\right).
    \tag{C18b}\label{eq:C18b}
\end{equation}

\emph{Step 3: Parent constraint.}
Since the parent must accommodate two such children ($k = 2\,k_\mathrm{child}$):
\begin{equation}
    M_\mathrm{split}
    \;=\; 2\,\max\!\left(2,\;\left\lceil\frac{2\,r_{95}}{\bar{n}}\right\rceil\right).
    \tag{C19}\label{eq:C19}
\end{equation}
\end{proof}

\bigskip

\textbf{Summary.}
The complete derivation chain is:
\[
\underbrace{\alpha < \tfrac{1}{2}}_{\text{diagnostic}}
\;\xrightarrow{\text{OAS}}\;
\underbrace{\tfrac{d_\mathrm{eff}}{N_g} < \tfrac{1}{2}}_{\text{expansion}}
\;\Longrightarrow\;
\underbrace{N_g > 2\,r_{95}}_{\text{sample bound}}
\;\Longrightarrow\;
\underbrace{G_{\mathrm{target}} = \min\!\left(C,\,\left\lfloor\tfrac{C\bar{n}}{2\,r_{95}}\right\rceil\right)}_{\text{target group count}}
\]
augmented by the rank-deficiency guard $N_g \geq d$ (Lemma~\ref{lem:nullspace}) and the split threshold $M_\mathrm{split}$ (Lemma~\ref{lem:split}).
The group-count quantities are computed from the currently seen data and updated after each phase, requiring no per-encoder tuning.

\begin{algorithm}[h]
\small
\caption{ProtoCIL Procedure}
\label{alg:protocil}
\begin{algorithmic}[1]
\REQUIRE Phases $\{P_t\}_{t=0}^{T-1}$, frozen encoder $f_\theta$, held-out fraction $\eta$
\ENSURE Prototypes $\{\boldsymbol{\mu}_c\}$, group mapping $g(\cdot)$, per-group $\boldsymbol{\Sigma}_g^{-1}$, $\log|\boldsymbol{\Sigma}_g|$

\FOR{each phase $P_t$}
    \STATE {$\triangleright$ Prototype and scatter computation}
    \FOR{each new class $c \in P_t$}
        \STATE Reserve $\eta$ fraction as held-out for split decisions; compute $\boldsymbol{\mu}_c$ and $\mathbf{S}_c$ from remainder
    \ENDFOR

    \STATE {$\triangleright$ Incremental grouping}
    \IF{$t = 0$}
        \STATE Place all classes into a single group $g_0$
    \ELSE
        \STATE Assign each new class to nearest group; update $\mathbf{S}_{g(c)} \leftarrow \mathbf{S}_{g(c)} + \mathbf{S}_c$
    \ENDIF

    \STATE {$\triangleright$ Target group count and splitting}
    \STATE Compute $r_{95}$, $G_{\mathrm{target}}$, split budget $B$, and $M_\text{split}$
    \WHILE{$B > 0$ and $\exists\, g$ with $|g| \geq M_\text{split}$}
        \STATE Search top-$k$ PC directions at quartile thresholds
        \IF{held-out accuracy improves}
            \STATE Accept split; $B \leftarrow B - 1$
        \ENDIF
    \ENDWHILE

    \STATE {$\triangleright$ Mahalanobis classification}
    \STATE Recompute $\boldsymbol{\mu}_c$ and $\mathbf{S}_g$ from all training samples, including held-out ones
    \STATE Finalise per-group $\boldsymbol{\Sigma}_g$ via LW shrinkage; classify via \eqref{eq:mahalanobis}
\ENDFOR
\end{algorithmic}
\end{algorithm}

\newpage
\section*{Appendix D: Additional Experimental Results}
\label{app:additional_results}

\paragraph{Homology-controlled evaluation.}\label{app:homology}
For each test protein of EC Number we record its maximum sequence identity to the training set with MMseqs2, both within the same phase and over all phases (Table~\ref{tab:homology}, left). Only 2.8\% of test proteins share 70\% or more identity with any training protein. We further evaluate on two stricter test sets that keep only the test proteins whose maximum identity to any training protein is below 50\% or 30\%, which are 4{,}482 and 1{,}018 of the 8{,}106 test proteins (Table~\ref{tab:homology}, right). The 30\% test set contains only proteins without close homologs in training, so all methods drop sharply, yet ProtoCIL remains the most accurate on average.

\paragraph{Stability of validated grouping.} On EC Number, the seven phases add 1{,}111, 1{,}189, 764, 444, 194, 159, and 71 new classes, so later phases add few classes to existing groups. We run ProtoCIL with three class orders. The final number of groups is 33 to 36 for ESM2-650M, 73 to 75 for ESM2-150M, 1 for GearNet, 9 to 12 for SaProt, and 3 to 31 for ProtBert, and the accuracy standard deviation across orders is 0.2, 0.2, 0.0, 0.5, and 1.7\% (Validated row of Table~\ref{tab:grouping_strategy_full}). To test sensitivity to the held-out samples, we keep the class order fixed and redraw the 10\% held-out set ten times for ESM2-650M on EC Number. ProtoCIL ends with 36 groups in nine of the ten runs and reaches $79.9\pm0.5\%$ accuracy. The classes assigned to each group differ between runs, so several partitions give similar accuracy and the result does not depend on one particular grouping.

\begin{table}[h]
\centering
\caption{Homology control on EC Number. Left: fraction of test proteins (\%) whose maximum identity to the training set exceeds a threshold. Right: average accuracy (\%) on the standard split and on the test proteins whose maximum identity to the training set is below 50\% or 30\%. Accuracy is averaged over the five encoders.}
\label{tab:homology}
\small
\begin{minipage}[t]{0.38\textwidth}
\centering
\begin{tabular}{l | cc}
\toprule
Identity & Same phase & Any phase \\
\midrule
$\geq 30\%$ & 86.8 & 87.4 \\
$\geq 50\%$ & 44.4 & 44.7 \\
$\geq 70\%$ & 2.8 & 2.8 \\
$\geq 90\%$ & 0.3 & 0.3 \\
\bottomrule
\end{tabular}
\end{minipage}\hfill
\begin{minipage}[t]{0.6\textwidth}
\centering
\resizebox{\linewidth}{!}{%
\begin{tabular}{l | cccc}
\toprule
Split & ProtoCIL & Deep SLDA & Strongest other & Joint MLP \\
\midrule
Standard & \textbf{72.9} & 65.3 & 68.5 (KLDA) & 68.9 \\
$<50\%$ identity & \textbf{62.3} & 55.3 & 56.5 (KLDA) & 55.2 \\
$<30\%$ identity & \textbf{31.0} & 29.9 & 26.7 (KLDA) & 23.7 \\
\bottomrule
\end{tabular}}
\end{minipage}
\end{table}

\begin{table*}[h]
\centering
\footnotesize
\setlength{\tabcolsep}{1.5pt}
\caption{Protocol sanity check by encoder. We report mean $\pm$ standard deviation over three seeds for Avg Acc, Forgetting, and Plasticity (\%) under different phase construction protocols. Random, finer-EC, mixed, and temporal protocols test whether ProtoCIL's gains depend on the EC-first-digit phase construction; EC denotes the main phase construction used in the main benchmark.}
\label{tab:protocol_sanity_full}
\vspace{2pt}
\renewcommand{\arraystretch}{1}
\resizebox{\textwidth}{!}{%
\begin{tabular}{@{}l | cccccc | cccccc@{}}
\toprule
& \multicolumn{6}{c}{\textbf{Enzyme Reaction (348 classes)}} 
& \multicolumn{6}{c}{\textbf{EC Number (3,932 classes)}} \\
\cmidrule(lr){2-7} \cmidrule(lr){8-13}
& ESM2 & ESM2 & GearNet & & & 
& ESM2 & ESM2 & GearNet & & & \\
\textbf{Protocol} 
& 650M & 150M & Edge & SaProt & ProtBert & Avg
& 650M & 150M & Edge & SaProt & ProtBert & Avg \\
\midrule

\multicolumn{13}{c}{\textbf{\textit{Average  (\%) $\uparrow$}}}\\
\midrule
Random
& 80.5\tiny{$\pm$0.6} & 75.9\tiny{$\pm$1.6} & 60.1\tiny{$\pm$0.8} & 74.4\tiny{$\pm$0.7} & \textbf{72.5}\tiny{$\pm$1.4} & 72.7\tiny{$\pm$7.6}
& 79.8\tiny{$\pm$0.5} & 75.8\tiny{$\pm$1.2} & 54.4\tiny{$\pm$2.9} & 76.2\tiny{$\pm$1.2} & 71.0\tiny{$\pm$2.1} & 71.5\tiny{$\pm$10.0} \\
Finer-EC
& 79.8\tiny{$\pm$1.0} & 75.6\tiny{$\pm$0.4} & 61.8\tiny{$\pm$0.2} & 75.1\tiny{$\pm$0.4} & 71.3\tiny{$\pm$1.2} & 72.7\tiny{$\pm$6.8}
& 80.1\tiny{$\pm$0.4} & 75.8\tiny{$\pm$0.3} & 50.2\tiny{$\pm$6.3} & 77.2\tiny{$\pm$0.5} & 72.3\tiny{$\pm$0.6} & 71.1\tiny{$\pm$12.0} \\
Mixed
& 77.9\tiny{$\pm$2.4} & 74.8\tiny{$\pm$1.9} & 56.8\tiny{$\pm$3.6} & 74.2\tiny{$\pm$1.7} & 71.4\tiny{$\pm$1.1} & 71.0\tiny{$\pm$8.3}
& 80.5\tiny{$\pm$0.5} & 76.4\tiny{$\pm$0.6} & 55.0\tiny{$\pm$0.9} & \textbf{78.9}\tiny{$\pm$1.0} & 72.1\tiny{$\pm$1.6} & 72.6\tiny{$\pm$10.3} \\
Temporal
& 79.5\tiny{$\pm$0.5} & 75.3\tiny{$\pm$0.7} & 61.5\tiny{$\pm$0.3} & 74.7\tiny{$\pm$1.6} & 71.3\tiny{$\pm$1.1} & 72.5\tiny{$\pm$6.8}
& \textbf{81.7}\tiny{$\pm$0.2} & \textbf{76.9}\tiny{$\pm$0.2} & 55.4\tiny{$\pm$0.4} & 76.9\tiny{$\pm$1.2} & \textbf{73.6}\tiny{$\pm$0.6} & \textbf{72.9}\tiny{$\pm$10.2} \\
\rowcolor{gray!15}
EC (main)
& \textbf{81.8}\tiny{$\pm$1.3} & \textbf{78.2}\tiny{$\pm$0.6} & \textbf{63.0}\tiny{$\pm$0.0} & \textbf{78.9}\tiny{$\pm$0.5} & 72.4\tiny{$\pm$1.8} & \textbf{74.9}\tiny{$\pm$7.5}
& 80.0\tiny{$\pm$0.2} & \textbf{76.9}\tiny{$\pm$0.2} & \textbf{57.0}\tiny{$\pm$0.0} & 77.8\tiny{$\pm$0.5} & 72.8\tiny{$\pm$1.7} & \textbf{72.9}\tiny{$\pm$9.3} \\

\midrule
\multicolumn{13}{c}{\textbf{\textit{Forgetting (\%) $\downarrow$}}}\\
\midrule
Random
& 4.6\tiny{$\pm$1.2} & 4.6\tiny{$\pm$1.7} & \textbf{3.9}\tiny{$\pm$0.2} & 4.8\tiny{$\pm$0.8} & 5.8\tiny{$\pm$0.3} & 4.7\tiny{$\pm$0.7}
& 1.8\tiny{$\pm$0.2} & 2.1\tiny{$\pm$0.4} & 2.5\tiny{$\pm$0.5} & \textbf{1.8}\tiny{$\pm$0.3} & 2.3\tiny{$\pm$0.5} & 2.1\tiny{$\pm$0.3} \\
Finer-EC
& 4.6\tiny{$\pm$1.4} & 4.3\tiny{$\pm$0.5} & 4.0\tiny{$\pm$0.4} & 4.5\tiny{$\pm$1.1} & 5.3\tiny{$\pm$0.3} & 4.5\tiny{$\pm$0.5}
& 1.8\tiny{$\pm$0.8} & 2.9\tiny{$\pm$0.4} & 6.1\tiny{$\pm$2.2} & 2.6\tiny{$\pm$0.9} & 4.1\tiny{$\pm$0.7} & 3.5\tiny{$\pm$1.7} \\
Mixed
& 4.4\tiny{$\pm$1.0} & 5.0\tiny{$\pm$0.5} & 7.2\tiny{$\pm$3.9} & 4.4\tiny{$\pm$0.4} & \textbf{5.0}\tiny{$\pm$0.1} & 5.2\tiny{$\pm$1.2}
& \textbf{1.6}\tiny{$\pm$0.2} & 2.0\tiny{$\pm$0.3} & \textbf{2.1}\tiny{$\pm$0.2} & 2.2\tiny{$\pm$0.2} & \textbf{2.0}\tiny{$\pm$0.4} & \textbf{2.0}\tiny{$\pm$0.2} \\
Temporal
& 5.5\tiny{$\pm$0.3} & 5.8\tiny{$\pm$0.3} & 4.8\tiny{$\pm$0.6} & 4.5\tiny{$\pm$0.9} & 6.4\tiny{$\pm$1.5} & 5.4\tiny{$\pm$0.8}
& 2.2\tiny{$\pm$0.2} & 2.8\tiny{$\pm$0.4} & 2.6\tiny{$\pm$0.0} & 4.1\tiny{$\pm$0.5} & 3.0\tiny{$\pm$1.1} & 2.9\tiny{$\pm$0.7} \\
\rowcolor{gray!15}
EC (main)
& \textbf{3.7}\tiny{$\pm$1.8} & \textbf{2.7}\tiny{$\pm$0.4} & 5.2\tiny{$\pm$2.5} & \textbf{3.8}\tiny{$\pm$1.6} & 5.9\tiny{$\pm$2.5} & \textbf{4.3}\tiny{$\pm$1.3}
& 1.8\tiny{$\pm$0.6} & \textbf{1.8}\tiny{$\pm$0.5} & 3.5\tiny{$\pm$1.1} & 2.9\tiny{$\pm$0.2} & 3.2\tiny{$\pm$1.5} & 2.6\tiny{$\pm$0.8} \\

\midrule
\multicolumn{13}{c}{\textbf{\textit{Plasticity (\%) $\uparrow$}}}\\
\midrule
Random
& 84.4\tiny{$\pm$1.3} & 79.5\tiny{$\pm$0.1} & 63.3\tiny{$\pm$1.0} & 78.4\tiny{$\pm$0.8} & \textbf{77.3}\tiny{$\pm$1.8} & 76.6\tiny{$\pm$7.9}
& 81.3\tiny{$\pm$0.7} & 77.5\tiny{$\pm$1.6} & 56.5\tiny{$\pm$3.2} & 77.7\tiny{$\pm$1.5} & 72.9\tiny{$\pm$2.5} & 73.2\tiny{$\pm$9.8} \\
Finer-EC
& 83.5\tiny{$\pm$0.6} & 78.7\tiny{$\pm$0.5} & 65.1\tiny{$\pm$0.2} & 79.0\tiny{$\pm$1.1} & 75.7\tiny{$\pm$1.0} & 76.4\tiny{$\pm$6.9}
& 81.5\tiny{$\pm$0.3} & 78.3\tiny{$\pm$0.5} & 55.4\tiny{$\pm$4.6} & 79.3\tiny{$\pm$0.4} & 75.7\tiny{$\pm$0.9} & 74.0\tiny{$\pm$10.6} \\
Mixed
& 81.6\tiny{$\pm$2.2} & 79.0\tiny{$\pm$1.4} & 62.9\tiny{$\pm$1.1} & 77.3\tiny{$\pm$1.7} & 75.5\tiny{$\pm$0.9} & 75.3\tiny{$\pm$7.3}
& 81.8\tiny{$\pm$0.4} & 78.0\tiny{$\pm$0.8} & 56.8\tiny{$\pm$1.0} & \textbf{80.6}\tiny{$\pm$0.9} & 73.6\tiny{$\pm$1.8} & 74.2\tiny{$\pm$10.2} \\
Temporal
& 84.3\tiny{$\pm$0.7} & 80.1\tiny{$\pm$0.4} & 65.5\tiny{$\pm$0.7} & 78.6\tiny{$\pm$1.0} & 76.7\tiny{$\pm$0.5} & 77.0\tiny{$\pm$7.0}
& \textbf{83.5}\tiny{$\pm$0.2} & \textbf{79.3}\tiny{$\pm$0.5} & 57.7\tiny{$\pm$0.4} & 80.4\tiny{$\pm$1.0} & \textbf{75.8}\tiny{$\pm$2.0} & \textbf{75.3}\tiny{$\pm$10.2} \\
\rowcolor{gray!15}
EC (main)
& \textbf{84.6}\tiny{$\pm$0.9} & \textbf{80.2}\tiny{$\pm$0.6} & \textbf{67.4}\tiny{$\pm$2.2} & \textbf{81.9}\tiny{$\pm$0.7} & 77.1\tiny{$\pm$2.4} & \textbf{78.2}\tiny{$\pm$6.6}
& 81.4\tiny{$\pm$0.5} & 78.3\tiny{$\pm$0.3} & \textbf{59.9}\tiny{$\pm$0.9} & 80.2\tiny{$\pm$0.7} & 75.4\tiny{$\pm$1.1} & 75.1\tiny{$\pm$8.8} \\
\bottomrule
\end{tabular}%
}
\renewcommand{\arraystretch}{1.0}
\end{table*}

\begin{table*}[h]
\centering
\footnotesize
\setlength{\tabcolsep}{1.5pt}
\caption{Full grouping strategy ablation by encoder. We report mean $\pm$ standard deviation over three seeds for Avg Acc and Forgetting (\%) under each grouping strategy across two datasets and five frozen encoders. The table expands the averaged main-text ablation and shows that validated grouping provides the most stable cross-encoder trade-off, especially avoiding the severe degradation of random or k-means grouping on the high-dimensional GearNet encoder. Bold indicates the unique best mean value within each encoder--dataset column. EC hierarchy keeps a single group in all runs and thus matches Global pooled in Table~\ref{tab:ablation}.}
\label{tab:grouping_strategy_full}
\vspace{2pt}
\renewcommand{\arraystretch}{1}
\resizebox{\textwidth}{!}{%
\begin{tabular}{@{}l | cccccc | cccccc@{}}
\toprule
& \multicolumn{6}{c}{\textbf{Enzyme Reaction (348 classes)}} 
& \multicolumn{6}{c}{\textbf{EC Number (3,932 classes)}} \\
\cmidrule(lr){2-7} \cmidrule(lr){8-13}
\textbf{Grouping} & ESM2 & ESM2 & GearNet & & & 
& ESM2 & ESM2 & GearNet & & & \\
\textbf{Strategy}
& 650M & 150M & Edge & SaProt & ProtBert & Avg
& 650M & 150M & Edge & SaProt & ProtBert & Avg \\
\midrule

\multicolumn{13}{c}{\textbf{\textit{Average  (\%) $\uparrow$}}}\\
\midrule
EC hierarchy
& 78.9\tiny{$\pm$0.0} & 70.8\tiny{$\pm$0.0} & 63.0\tiny{$\pm$0.0} & 77.1\tiny{$\pm$0.0} & 73.4\tiny{$\pm$0.0} & 72.6\tiny{$\pm$6.2}
& 77.2\tiny{$\pm$0.0} & 73.1\tiny{$\pm$0.0} & 57.0\tiny{$\pm$0.0} & 77.1\tiny{$\pm$0.0} & \textbf{72.9}\tiny{$\pm$0.0} & 71.4\tiny{$\pm$8.3} \\
K-means
& 79.8\tiny{$\pm$1.9} & 76.9\tiny{$\pm$0.5} & 44.0\tiny{$\pm$2.4} & 74.4\tiny{$\pm$1.0} & 72.4\tiny{$\pm$1.0} & 69.5\tiny{$\pm$14.5}
& 79.4\tiny{$\pm$0.5} & 75.3\tiny{$\pm$0.5} & 31.8\tiny{$\pm$3.6} & 73.2\tiny{$\pm$0.4} & 65.7\tiny{$\pm$0.5} & 65.1\tiny{$\pm$19.3} \\
Random
& 81.1\tiny{$\pm$1.1} & 77.1\tiny{$\pm$0.3} & 41.5\tiny{$\pm$4.2} & 75.4\tiny{$\pm$1.4} & \textbf{75.4}\tiny{$\pm$0.3} & 70.1\tiny{$\pm$16.2}
& \textbf{80.5}\tiny{$\pm$0.4} & 76.2\tiny{$\pm$0.3} & 30.5\tiny{$\pm$1.9} & 76.0\tiny{$\pm$0.9} & 66.9\tiny{$\pm$2.1} & 66.0\tiny{$\pm$20.5} \\
\rowcolor{gray!15}
Validated
& \textbf{81.8}\tiny{$\pm$1.3} & \textbf{78.2}\tiny{$\pm$0.6} & 63.0\tiny{$\pm$0.0} & \textbf{78.9}\tiny{$\pm$0.5} & 72.4\tiny{$\pm$1.8} & \textbf{74.9}\tiny{$\pm$7.5}
& 80.0\tiny{$\pm$0.2} & \textbf{76.9}\tiny{$\pm$0.2} & 57.0\tiny{$\pm$0.0} & \textbf{77.8}\tiny{$\pm$0.5} & 72.8\tiny{$\pm$1.7} & \textbf{72.9}\tiny{$\pm$9.3} \\

\midrule
\multicolumn{13}{c}{\textbf{\textit{Forgetting (\%) $\downarrow$}}}\\
\midrule
EC hierarchy
& 4.6\tiny{$\pm$1.3} & 6.6\tiny{$\pm$1.0} & 5.2\tiny{$\pm$2.5} & 4.7\tiny{$\pm$0.9} & 4.8\tiny{$\pm$1.3} & 5.2\tiny{$\pm$0.8}
& 3.8\tiny{$\pm$0.6} & 4.1\tiny{$\pm$1.2} & 3.5\tiny{$\pm$1.1} & 3.6\tiny{$\pm$1.0} & 3.8\tiny{$\pm$1.2} & 3.7\tiny{$\pm$0.2} \\
K-means
& \textbf{3.3}\tiny{$\pm$1.2} & 3.7\tiny{$\pm$0.3} & 18.4\tiny{$\pm$2.7} & 4.9\tiny{$\pm$2.4} & 5.2\tiny{$\pm$1.8} & 7.1\tiny{$\pm$6.4}
& 2.2\tiny{$\pm$0.8} & 2.0\tiny{$\pm$0.3} & 12.9\tiny{$\pm$6.4} & 3.6\tiny{$\pm$1.1} & 6.1\tiny{$\pm$1.2} & 5.4\tiny{$\pm$4.5} \\
Random
& 3.6\tiny{$\pm$1.8} & 4.2\tiny{$\pm$1.2} & 22.2\tiny{$\pm$2.1} & 6.2\tiny{$\pm$3.0} & \textbf{4.2}\tiny{$\pm$0.9} & 8.1\tiny{$\pm$8.0}
& 1.8\tiny{$\pm$0.4} & 2.9\tiny{$\pm$0.5} & 14.7\tiny{$\pm$6.2} & \textbf{2.5}\tiny{$\pm$0.8} & 7.6\tiny{$\pm$2.3} & 5.9\tiny{$\pm$5.4} \\
\rowcolor{gray!15}
Validated
& 3.7\tiny{$\pm$1.8} & \textbf{2.7}\tiny{$\pm$0.4} & 5.2\tiny{$\pm$2.5} & \textbf{3.8}\tiny{$\pm$1.6} & 5.9\tiny{$\pm$2.5} & \textbf{4.3}\tiny{$\pm$1.3}
& 1.8\tiny{$\pm$0.6} & \textbf{1.8}\tiny{$\pm$0.5} & 3.5\tiny{$\pm$1.1} & 2.9\tiny{$\pm$0.2} & \textbf{3.2}\tiny{$\pm$1.5} & \textbf{2.6}\tiny{$\pm$0.8} \\
\bottomrule
\end{tabular}%
}
\renewcommand{\arraystretch}{1.0}
\end{table*}

\begin{table*}[h]
\centering
\caption{Temporal protocol with baselines by encoder. Classes arrive in chronological order of EC number creation, split into seven phases of equal size. On EC Number the phases span 1961--1965, 1965--1976, 1976--1990, 1990--2005, 2005--2011, 2011--2015, and 2015--2021. On Enzyme Reaction the first three phases come from the original 1961 list and the rest span 1961--1965, 1965--1972, 1972--1984, and 1984--2019 (Appendix B.3). We report Avg Acc and Forgetting (\%), mean$\pm$std over three seeds.}
\label{tab:temporal}
\resizebox{\textwidth}{!}{%
\begin{tabular}{l|ccccc|ccccc}
\toprule
& \multicolumn{5}{c|}{\textbf{Enzyme Reaction}} & \multicolumn{5}{c}{\textbf{EC Number}} \\
& ESM2 & ESM2 & & & & ESM2 & ESM2 & & & \\
\textbf{Method} & 650M & 150M & GearNet & SaProt & ProtBert & 650M & 150M & GearNet & SaProt & ProtBert \\
\midrule
\multicolumn{11}{c}{\textbf{\textit{Average Accuracy (\%) $\uparrow$}}}\\
\midrule
FeCAM (ridge) & 71.0\tiny{$\pm$0.2} & 64.6\tiny{$\pm$0.3} & 40.8\tiny{$\pm$0.4} & 67.5\tiny{$\pm$0.1} & \underline{67.6}\tiny{$\pm$0.3} & 43.9\tiny{$\pm$0.1} & 40.3\tiny{$\pm$0.1} & 25.0\tiny{$\pm$0.0} & 34.5\tiny{$\pm$0.1} & 17.3\tiny{$\pm$0.2} \\
FeCAM (orig.) & 59.6\tiny{$\pm$0.3} & 45.7\tiny{$\pm$0.1} & 34.1\tiny{$\pm$0.5} & 56.1\tiny{$\pm$0.2} & 35.3\tiny{$\pm$0.3} & 74.4\tiny{$\pm$0.2} & 67.9\tiny{$\pm$0.1} & 41.1\tiny{$\pm$0.2} & 66.1\tiny{$\pm$0.1} & 51.7\tiny{$\pm$0.1} \\
DER++ & 57.4\tiny{$\pm$1.1} & 49.8\tiny{$\pm$0.8} & 34.5\tiny{$\pm$1.6} & 53.7\tiny{$\pm$1.4} & 47.8\tiny{$\pm$1.3} & 53.3\tiny{$\pm$0.6} & 45.3\tiny{$\pm$0.1} & 25.3\tiny{$\pm$0.4} & 45.3\tiny{$\pm$1.5} & 46.3\tiny{$\pm$0.3} \\
RanPAC & 74.0\tiny{$\pm$0.2} & 69.2\tiny{$\pm$0.3} & 23.1\tiny{$\pm$0.7} & \underline{71.0}\tiny{$\pm$0.4} & 65.7\tiny{$\pm$0.5} & 70.7\tiny{$\pm$0.4} & 65.2\tiny{$\pm$0.5} & 23.1\tiny{$\pm$0.3} & 65.1\tiny{$\pm$0.4} & 58.0\tiny{$\pm$0.4} \\
Deep SLDA & 67.5\tiny{$\pm$0.0} & 63.0\tiny{$\pm$0.3} & 42.0\tiny{$\pm$0.4} & 70.2\tiny{$\pm$0.1} & 67.4\tiny{$\pm$0.1} & 72.9\tiny{$\pm$0.1} & 73.4\tiny{$\pm$0.1} & 46.2\tiny{$\pm$0.1} & \underline{75.1}\tiny{$\pm$0.2} & \underline{68.1}\tiny{$\pm$0.2} \\
KLDA & \underline{75.3}\tiny{$\pm$0.1} & \underline{72.4}\tiny{$\pm$0.3} & \underline{54.5}\tiny{$\pm$1.1} & 70.7\tiny{$\pm$0.2} & 67.2\tiny{$\pm$0.4} & \underline{77.3}\tiny{$\pm$0.3} & \underline{74.0}\tiny{$\pm$0.4} & \underline{52.0}\tiny{$\pm$0.5} & 73.6\tiny{$\pm$0.3} & 67.5\tiny{$\pm$0.4} \\
\rowcolor{gray!15} \textbf{ProtoCIL} & \textbf{79.5}\tiny{$\pm$0.5} & \textbf{75.3}\tiny{$\pm$0.7} & \textbf{61.5}\tiny{$\pm$0.3} & \textbf{74.7}\tiny{$\pm$1.6} & \textbf{71.3}\tiny{$\pm$1.1} & \textbf{81.7}\tiny{$\pm$0.2} & \textbf{76.9}\tiny{$\pm$0.2} & \textbf{55.4}\tiny{$\pm$0.4} & \textbf{76.9}\tiny{$\pm$1.2} & \textbf{73.6}\tiny{$\pm$0.6} \\
\midrule
\multicolumn{11}{c}{\textbf{\textit{Forgetting (\%) $\downarrow$}}}\\
\midrule
FeCAM (ridge) & 10.7\tiny{$\pm$0.1} & 11.3\tiny{$\pm$0.1} & 9.2\tiny{$\pm$0.4} & 10.4\tiny{$\pm$0.3} & 8.1\tiny{$\pm$0.4} & 8.0\tiny{$\pm$0.1} & 7.8\tiny{$\pm$0.1} & 4.1\tiny{$\pm$0.0} & 6.2\tiny{$\pm$0.1} & 7.2\tiny{$\pm$0.0} \\
FeCAM (orig.) & 10.1\tiny{$\pm$0.3} & 10.8\tiny{$\pm$0.6} & 7.1\tiny{$\pm$0.7} & 10.2\tiny{$\pm$0.6} & \underline{6.2}\tiny{$\pm$0.8} & 4.4\tiny{$\pm$0.1} & 4.3\tiny{$\pm$0.1} & 3.7\tiny{$\pm$0.2} & \underline{4.1}\tiny{$\pm$0.1} & \underline{3.6}\tiny{$\pm$0.0} \\
DER++ & 23.2\tiny{$\pm$0.5} & 26.5\tiny{$\pm$0.6} & 31.2\tiny{$\pm$0.9} & 21.9\tiny{$\pm$0.5} & 25.0\tiny{$\pm$1.6} & 27.7\tiny{$\pm$0.3} & 28.8\tiny{$\pm$0.4} & 35.8\tiny{$\pm$0.6} & 31.1\tiny{$\pm$0.4} & 30.5\tiny{$\pm$0.1} \\
RanPAC & 6.8\tiny{$\pm$0.9} & 6.9\tiny{$\pm$0.9} & 8.0\tiny{$\pm$1.3} & 6.4\tiny{$\pm$0.6} & 6.3\tiny{$\pm$0.6} & 5.5\tiny{$\pm$0.2} & 6.0\tiny{$\pm$0.2} & 4.1\tiny{$\pm$0.2} & 5.1\tiny{$\pm$0.1} & 6.6\tiny{$\pm$0.1} \\
Deep SLDA & 11.8\tiny{$\pm$0.3} & 11.2\tiny{$\pm$0.3} & 8.7\tiny{$\pm$0.6} & 8.8\tiny{$\pm$0.2} & 8.7\tiny{$\pm$0.3} & 8.2\tiny{$\pm$0.1} & 5.8\tiny{$\pm$0.1} & 3.1\tiny{$\pm$0.2} & 4.3\tiny{$\pm$0.0} & 6.0\tiny{$\pm$0.0} \\
KLDA & \textbf{2.0}\tiny{$\pm$0.5} & \textbf{1.9}\tiny{$\pm$0.3} & \textbf{1.9}\tiny{$\pm$1.0} & \textbf{2.8}\tiny{$\pm$0.3} & \textbf{1.5}\tiny{$\pm$0.4} & \underline{3.5}\tiny{$\pm$0.1} & \underline{3.9}\tiny{$\pm$0.1} & \underline{2.8}\tiny{$\pm$0.1} & \textbf{3.4}\tiny{$\pm$0.1} & 3.7\tiny{$\pm$0.1} \\
\rowcolor{gray!15} \textbf{ProtoCIL} & \underline{5.5}\tiny{$\pm$0.3} & \underline{5.8}\tiny{$\pm$0.3} & \underline{4.8}\tiny{$\pm$0.6} & \underline{4.5}\tiny{$\pm$0.9} & 6.4\tiny{$\pm$1.5} & \textbf{2.2}\tiny{$\pm$0.2} & \textbf{2.8}\tiny{$\pm$0.4} & \textbf{2.6}\tiny{$\pm$0.0} & \underline{4.1}\tiny{$\pm$0.5} & \textbf{3.0}\tiny{$\pm$1.1} \\
\bottomrule
\end{tabular}}
\end{table*}

\begin{table}[h]
\centering
\caption{Sensitivity to the shrinkage threshold $c$ in the constraint $\alpha < c$ (Avg Acc \%, mean$\pm$std over 3 seeds). $c{=}1/2$ is the default used throughout the paper.}
\label{tab:alpha_sensitivity}
\small
\begin{tabular}{l | ccc | ccc}
\toprule
& \multicolumn{3}{c|}{\textbf{Enzyme Reaction}} & \multicolumn{3}{c}{\textbf{EC Number}} \\
\textbf{Encoder} & $c{=}1/2$ & $c{=}1/3$ & $c{=}1/4$ & $c{=}1/2$ & $c{=}1/3$ & $c{=}1/4$ \\
\midrule
ESM2 650M & 81.8$\pm$1.3 & 81.3$\pm$0.8 & 82.0$\pm$0.5 & 80.0$\pm$0.2 & 80.4$\pm$0.2 & 80.4$\pm$0.4 \\
ESM2 150M & 78.2$\pm$0.6 & 78.6$\pm$0.7 & 78.2$\pm$0.6 & 76.9$\pm$0.2 & 77.0$\pm$0.4 & 76.6$\pm$0.2 \\
SaProt    & 78.9$\pm$0.5 & 78.2$\pm$1.2 & 78.7$\pm$0.5 & 77.8$\pm$0.5 & 77.9$\pm$0.7 & 77.9$\pm$0.7 \\
ProtBert  & 72.4$\pm$1.8 & 72.1$\pm$0.5 & 72.5$\pm$1.7 & 72.8$\pm$1.7 & 73.5$\pm$0.7 & 73.0$\pm$1.5 \\
GearNet   & 63.0$\pm$0.0 & 63.0$\pm$0.0 & 63.0$\pm$0.0 & 57.0$\pm$0.0 & 57.0$\pm$0.0 & 57.0$\pm$0.0 \\
\midrule
Avg       & 74.9 & 74.6 & 74.9 & 72.9 & 73.2 & 73.0 \\
\bottomrule
\end{tabular}
\end{table}

\begin{table*}[h]
\centering
\caption{Baselines with fixed hyperparameters (as in Table~\ref{tab:main}) and with per-encoder hyperparameters tuned on a held-out validation split (Avg Acc \%, mean$\pm$std over 3 seeds). ProtoCIL uses no tuning.}
\label{tab:tuning}
\footnotesize
\setlength{\tabcolsep}{1.5pt}
\renewcommand{\arraystretch}{1}
\resizebox{\textwidth}{!}{%
\begin{tabular}{@{}ll | cccccc | cccccc@{}}
\toprule
& & \multicolumn{6}{c}{\textbf{Enzyme Reaction (348 classes)}} & \multicolumn{6}{c}{\textbf{EC Number (3,932 classes)}} \\
& & ESM2 & ESM2 & GearNet & & & & ESM2 & ESM2 & GearNet & & & \\
\textbf{Method} & \textbf{HP} & 650M & 150M & Edge & SaProt & ProtBert & Avg & 650M & 150M & Edge & SaProt & ProtBert & Avg \\
\midrule
\multirow{2}{*}{RanPAC} & fixed & 74.3\tiny{$\pm$0.0} & 70.5\tiny{$\pm$0.0} & 21.8\tiny{$\pm$0.0} & 73.5\tiny{$\pm$0.0} & 65.8\tiny{$\pm$0.0} & 61.2 & 71.2\tiny{$\pm$0.0} & 65.9\tiny{$\pm$0.0} & 24.8\tiny{$\pm$0.0} & 66.5\tiny{$\pm$0.0} & 59.9\tiny{$\pm$0.0} & 57.7 \\
& tuned & 77.3\tiny{$\pm$0.1} & 72.0\tiny{$\pm$0.0} & 60.7\tiny{$\pm$0.4} & 76.7\tiny{$\pm$0.1} & 69.6\tiny{$\pm$0.0} & 71.3 & 52.4\tiny{$\pm$10.6} & 65.9\tiny{$\pm$0.0} & 43.0\tiny{$\pm$0.0} & 73.8\tiny{$\pm$0.0} & 65.0\tiny{$\pm$0.0} & 60.0 \\
\midrule
\multirow{2}{*}{\shortstack[l]{FeCAM\\(orig.)}} & fixed & 61.9\tiny{$\pm$0.0} & 49.6\tiny{$\pm$0.0} & 35.5\tiny{$\pm$0.0} & 60.1\tiny{$\pm$0.0} & 38.4\tiny{$\pm$0.0} & 49.1 & 71.8\tiny{$\pm$0.0} & 65.5\tiny{$\pm$0.0} & 39.1\tiny{$\pm$0.0} & 64.3\tiny{$\pm$0.0} & 51.0\tiny{$\pm$0.0} & 58.3 \\
& tuned & 61.6\tiny{$\pm$0.0} & 52.6\tiny{$\pm$0.0} & 48.6\tiny{$\pm$0.0} & 61.0\tiny{$\pm$0.0} & 47.3\tiny{$\pm$0.0} & 54.2 & 72.8\tiny{$\pm$0.0} & 66.5\tiny{$\pm$0.0} & 42.4\tiny{$\pm$0.0} & 64.4\tiny{$\pm$0.0} & 53.5\tiny{$\pm$0.0} & 59.9 \\
\midrule
\multirow{2}{*}{DER++} & fixed & 66.8\tiny{$\pm$3.1} & 61.2\tiny{$\pm$5.2} & 33.1\tiny{$\pm$2.7} & 62.0\tiny{$\pm$1.8} & 54.7\tiny{$\pm$5.0} & 55.6 & 59.9\tiny{$\pm$5.9} & 53.6\tiny{$\pm$6.8} & 31.3\tiny{$\pm$5.7} & 52.2\tiny{$\pm$7.2} & 54.0\tiny{$\pm$6.6} & 50.2 \\
& tuned & 68.4\tiny{$\pm$3.6} & 61.4\tiny{$\pm$3.4} & 40.1\tiny{$\pm$3.1} & 63.0\tiny{$\pm$4.1} & 56.2\tiny{$\pm$5.8} & 57.8 & 60.1\tiny{$\pm$5.6} & 54.0\tiny{$\pm$6.8} & 32.1\tiny{$\pm$5.5} & 52.2\tiny{$\pm$6.9} & 54.6\tiny{$\pm$7.0} & 50.6 \\
\midrule
\rowcolor{gray!15} ProtoCIL & none & 81.8\tiny{$\pm$1.3} & 78.2\tiny{$\pm$0.6} & 63.0\tiny{$\pm$0.0} & 78.9\tiny{$\pm$0.5} & 72.4\tiny{$\pm$1.8} & 74.9 & 80.0\tiny{$\pm$0.2} & 76.9\tiny{$\pm$0.2} & 57.0\tiny{$\pm$0.0} & 77.8\tiny{$\pm$0.5} & 72.8\tiny{$\pm$1.7} & 72.9 \\
\bottomrule
\end{tabular}%
}
\end{table*}

\begin{figure*}[h]
\centering
\includegraphics[width=\textwidth]{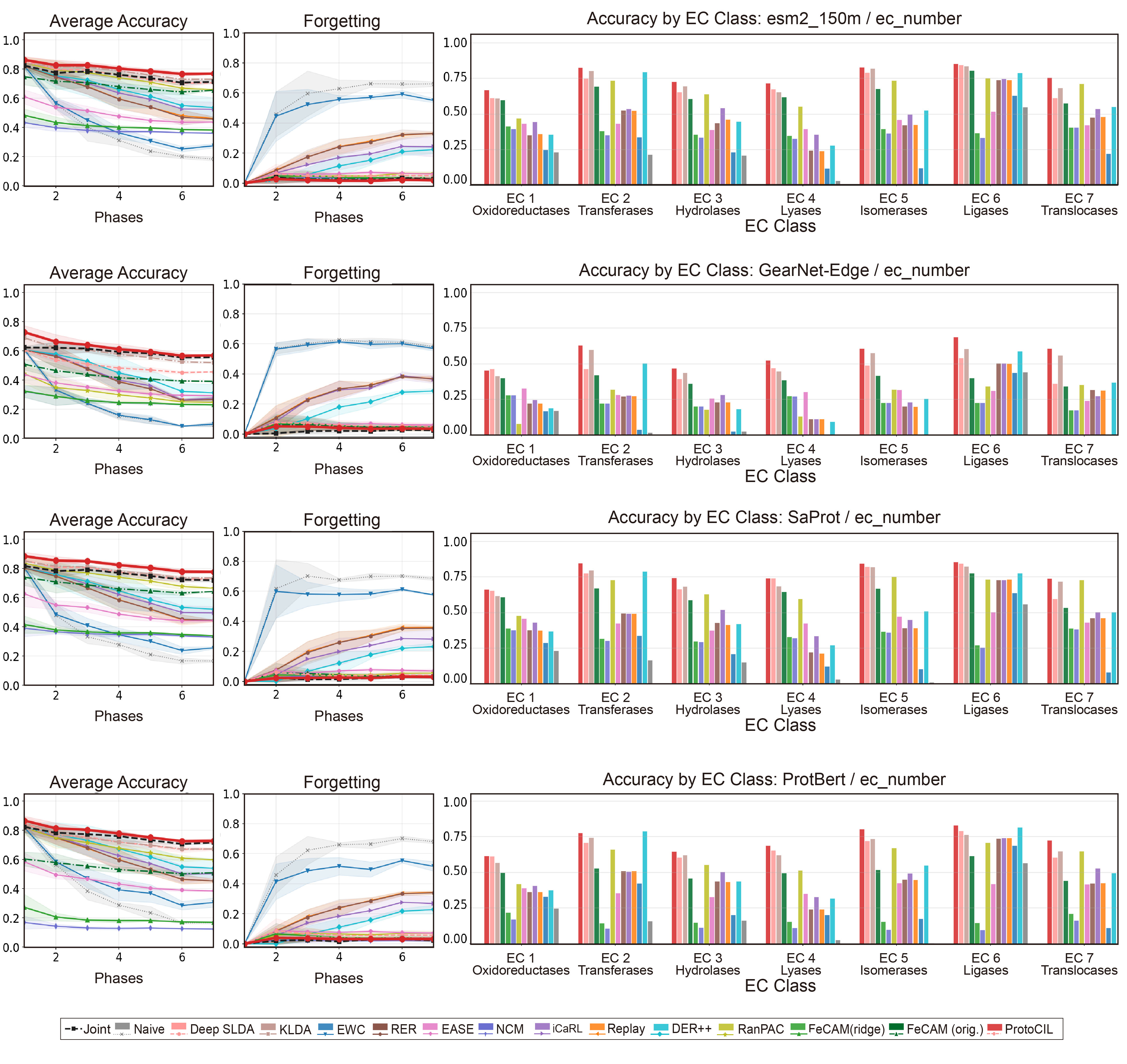}
\caption{Per-encoder results on EC Number. \textbf{Left:} Average accuracy over phases. \textbf{Middle:} Forgetting over phases. \textbf{Right:} Final accuracy by EC class. ProtoCIL (red) maintains the highest accuracy on average and low forgetting across all five encoders, while parametric methods forget substantially as phases increase.}
\label{fig:ecnumber_curves}
\end{figure*}

\begin{figure*}[h]
\centering
\includegraphics[width=\textwidth]{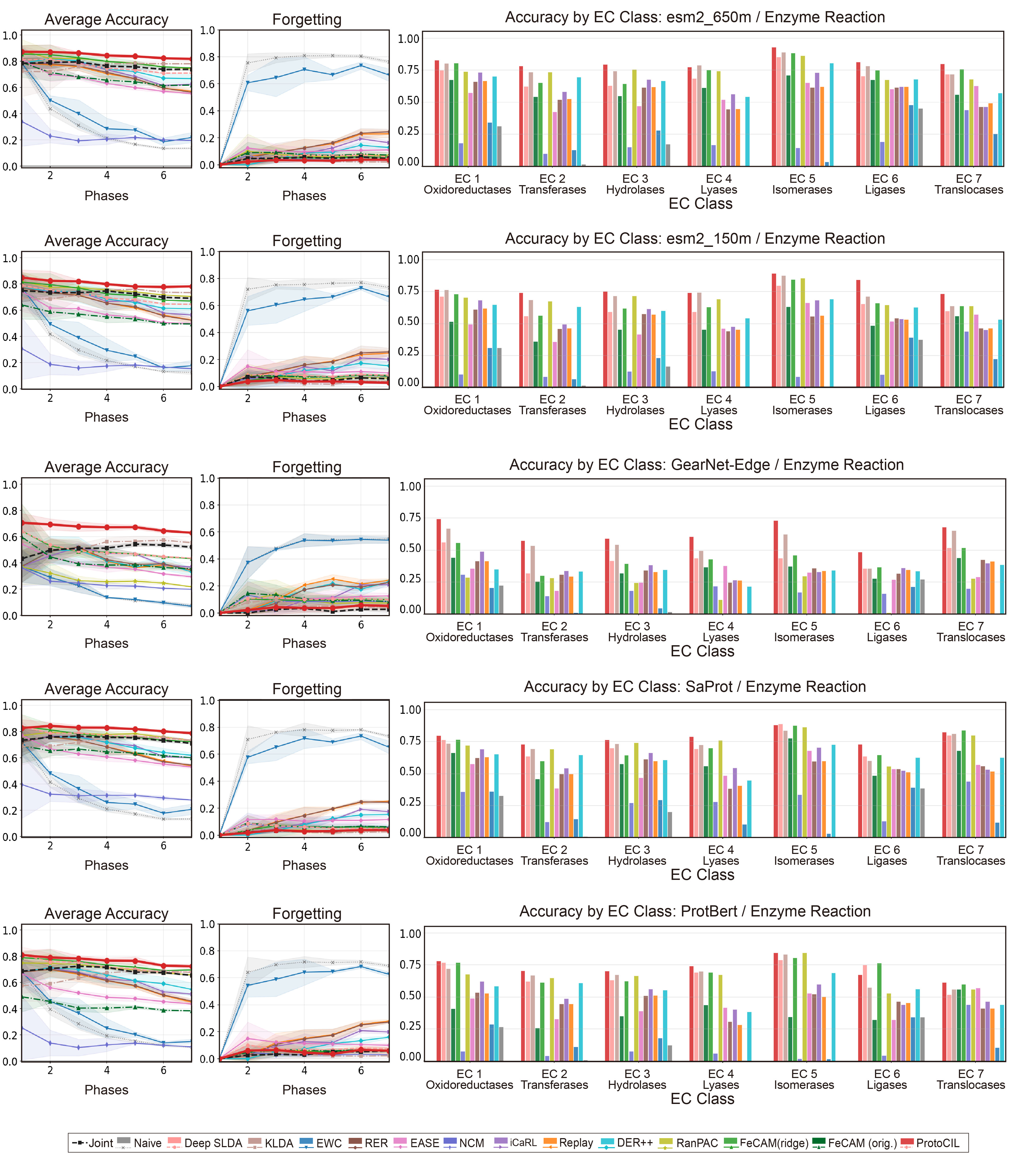}
\caption{Per-encoder results on Enzyme Reaction. \textbf{Left:} Average accuracy over phases. \textbf{Middle:} Forgetting over phases. \textbf{Right:} Final accuracy by reaction type. ProtoCIL (red) maintains the highest accuracy on average and low forgetting across all five encoders, while parametric methods forget substantially as phases increase.}
\label{fig:enzyme_reaction_curves}
\end{figure*}

\begin{figure*}[h]
\centering
\includegraphics[width=\textwidth]{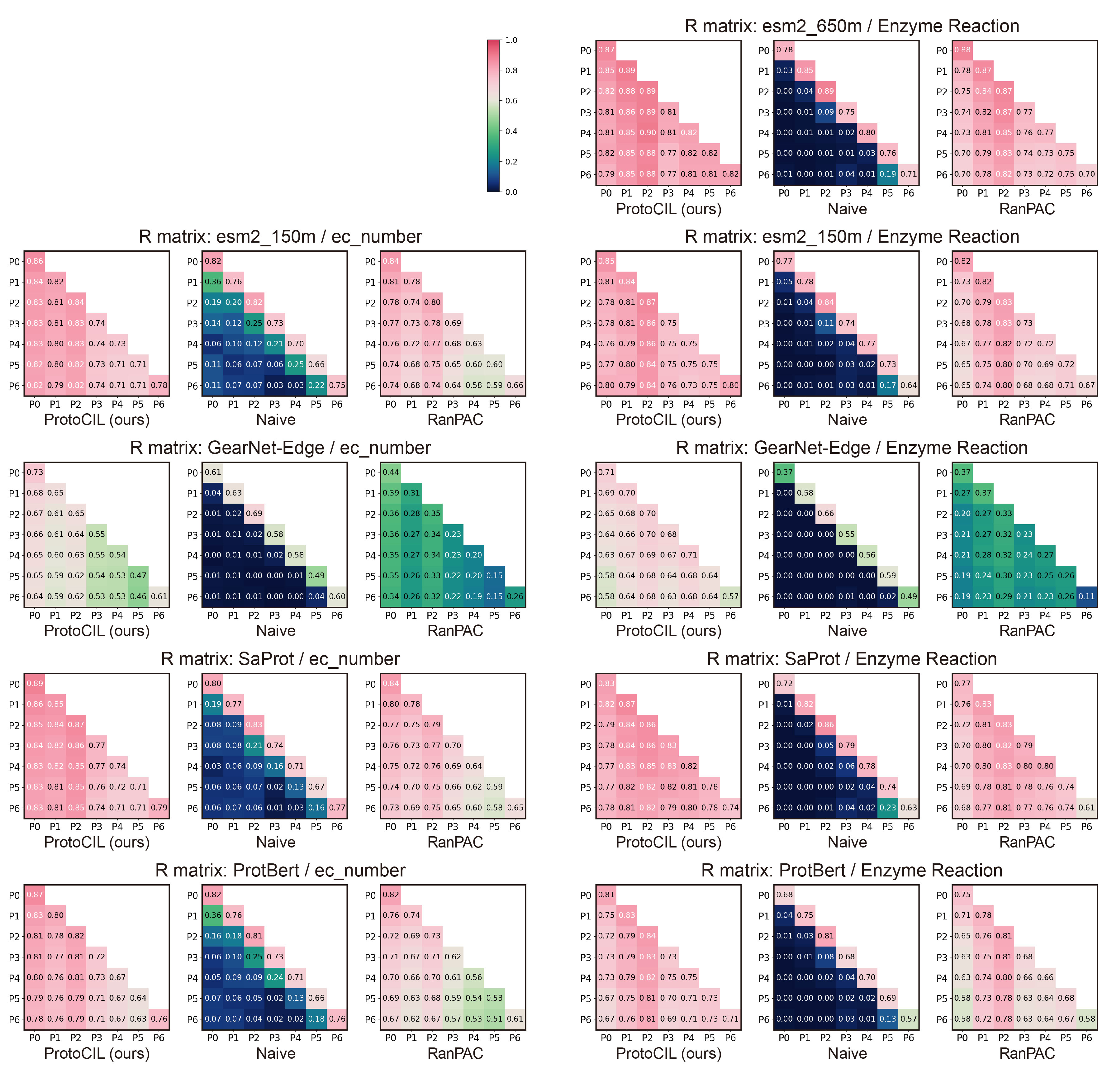}
\caption{Phase-wise accuracy matrices for all five encoders. \textbf{Left column:} EC Number. \textbf{Right column:} Enzyme Reaction. For each encoder, ProtoCIL, Naive, and RanPAC are shown from left to right. Each entry $R_{ij}$ is the test accuracy on phase $P_i$ after training up to phase $P_j$. ProtoCIL preserves high accuracy across phases, while Naive suffers severe forgetting and RanPAC degrades gradually as classes accumulate.}
\label{fig:appendix_rmatrix}
\end{figure*}

\begin{figure*}[t]
\centering
\includegraphics[width=\textwidth]{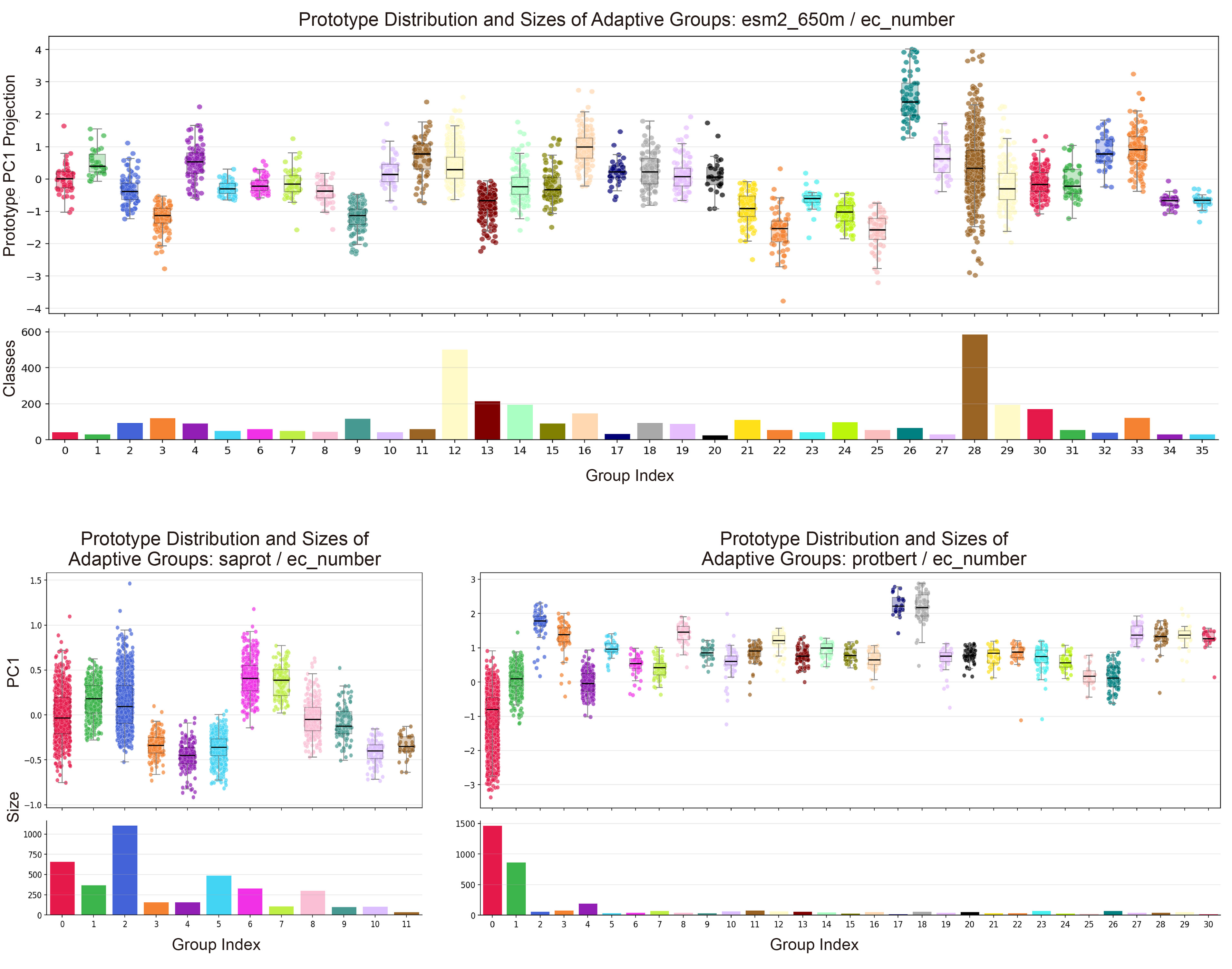}
\caption{
Prototype distributions and group sizes learned by ProtoCIL on EC Number.
Each panel visualizes one frozen protein encoder, where the upper subpanel shows the PC1 projection of class prototypes within each adaptive group and the lower subpanel shows the corresponding group size.
The results illustrate that different encoders induce substantially different prototype geometries and group-size distributions, motivating encoder-adaptive group-wise covariance estimation rather than using a fixed grouping rule.
}
\label{fig:appendix_prototype_groups_ecnumber}
\end{figure*}

%% file: references.bib
@article{masana2022class,
  author={Masana, Marc and Liu, Xialei and Twardowski, Bartłomiej and Menta, Mikel and Bagdanov, Andrew D. and van de Weijer, Joost},
  journal={IEEE Transactions on Pattern Analysis and Machine Intelligence}, 
  title={Class-Incremental Learning: Survey and Performance Evaluation on Image Classification}, 
  year={2023},
  volume={45},
  number={5},
  pages={5513-5533},
  doi={10.1109/TPAMI.2022.3213473}}

@misc{sledzieski2025copep,
      title={CoPeP: Benchmarking Continual Pretraining for Protein Language Models}, 
      author={Darshan Patil and Pranshu Malviya and Mathieu Reymond and Quentin Fournier and Sarath Chandar},
      year={2026},
      eprint={2603.00253},
      archivePrefix={arXiv},
      primaryClass={cs.LG},
      url={https://arxiv.org/abs/2603.00253}, 
}

@inproceedings{lopez2017gradient,
    author = {Lopez-Paz, David and Ranzato, Marc'Aurelio},
    title = {Gradient episodic memory for continual learning},
    year = {2017},
    isbn = {9781510860964},
    publisher = {Curran Associates Inc.},
    address = {Red Hook, NY, USA},
    booktitle = {Proceedings of the 31st International Conference on Neural Information Processing Systems},
    pages = {6470–6479},
    numpages = {10},
    location = {Long Beach, California, USA},
    series = {NIPS'17}
}

@inproceedings{chaudhry2018riemannian,
  author    = {Chaudhry, Arslan and Dokania, Puneet K. and Ajanthan, Thalaiyasingam and Torr, Philip H. S.},
  title     = {Riemannian Walk for Incremental Learning: Understanding Forgetting and Intransigence},
  booktitle = {Proceedings of the European Conference on Computer Vision (ECCV)},
  pages     = {556--572},
  year      = {2018},
  doi       = {10.1007/978-3-030-01252-6_33},
  url       = {https://doi.org/10.1007/978-3-030-01252-6_33}
}

@article{lin2023evolutionary,
author = {Zeming Lin  and Halil Akin  and Roshan Rao  and Brian Hie  and Zhongkai Zhu  and Wenting Lu  and Nikita Smetanin  and Robert Verkuil  and Ori Kabeli  and Yaniv Shmueli  and Allan dos Santos Costa  and Maryam Fazel-Zarandi  and Tom Sercu  and Salvatore Candido  and Alexander Rives },
title = {Evolutionary-scale prediction of atomic-level protein structure with a language model},
journal = {Science},
volume = {379},
number = {6637},
pages = {1123-1130},
year = {2023},
doi = {10.1126/science.ade2574},
URL = {https://www.science.org/doi/abs/10.1126/science.ade2574}
}

@inproceedings{su2024saprot,
 author = {Su, Jin and Han, Chenchen and Zhou, Yuyang and Shan, Junjie and Zhou, Xibin and Yuan, Fajie},
 booktitle = {International Conference on Learning Representations},
 editor = {B. Kim and Y. Yue and S. Chaudhuri and K. Fragkiadaki and M. Khan and Y. Sun},
 pages = {6987--7009},
 title = {SaProt: Protein Language Modeling with Structure-aware Vocabulary},
 url = {https://proceedings.iclr.cc/paper_files/paper/2024/file/1c42513b8895ab11fbbb5b7e8e6b6b02-Paper-Conference.pdf},
 volume = {2024},
 year = {2024}
}

@article{elnaggar2022prottrans,
  author={Elnaggar, Ahmed and Heinzinger, Michael and Dallago, Christian and Rehawi, Ghalia and Wang, Yu and Jones, Llion and Gibbs, Tom and Feher, Tamas and Angerer, Christoph and Steinegger, Martin and Bhowmik, Debsindhu and Rost, Burkhard},
  journal={IEEE Transactions on Pattern Analysis and Machine Intelligence}, 
  title={ProtTrans: Toward Understanding the Language of Life Through Self-Supervised Learning}, 
  year={2022},
  volume={44},
  number={10},
  pages={7112-7127},
  doi={10.1109/TPAMI.2021.3095381}}

@article{kirkpatrick2017overcoming,
author = {James Kirkpatrick  and Razvan Pascanu  and Neil Rabinowitz  and Joel Veness  and Guillaume Desjardins  and Andrei A. Rusu  and Kieran Milan  and John Quan  and Tiago Ramalho  and Agnieszka Grabska-Barwinska  and Demis Hassabis  and Claudia Clopath  and Dharshan Kumaran  and Raia Hadsell },
title = {Overcoming catastrophic forgetting in neural networks},
journal = {Proceedings of the National Academy of Sciences},
volume = {114},
number = {13},
pages = {3521-3526},
year = {2017},
doi = {10.1073/pnas.1611835114},
URL = {https://www.pnas.org/doi/abs/10.1073/pnas.1611835114},
eprint = {https://www.pnas.org/doi/pdf/10.1073/pnas.1611835114}
}

@inproceedings{rebuffi2017icarl,
  author={Rebuffi, Sylvestre-Alvise and Kolesnikov, Alexander and Sperl, Georg and Lampert, Christoph H.},
  booktitle={2017 IEEE Conference on Computer Vision and Pattern Recognition (CVPR)}, 
  title={iCaRL: Incremental Classifier and Representation Learning}, 
  year={2017},
  volume={},
  number={},
  pages={5533-5542},
  doi={10.1109/CVPR.2017.587}}

@inproceedings{buzzega2020dark,
author = {Buzzega, Pietro and Boschini, Matteo and Porrello, Angelo and Abati, Davide and Calderara, Simone},
title = {Dark experience for general continual learning: a strong, simple baseline},
year = {2020},
isbn = {9781713829546},
publisher = {Curran Associates Inc.},
address = {Red Hook, NY, USA},
booktitle = {Proceedings of the 34th International Conference on Neural Information Processing Systems},
articleno = {1335},
numpages = {11},
location = {Vancouver, BC, Canada},
series = {NIPS '20}
}

@inproceedings{goswami2024fecam,
author = {Goswami, Dipam and Liu, Yuyang and Twardowski, Bart\l{}omiej and van de Weijer, Joost},
title = {FeCAM: exploiting the heterogeneity of class distributions in exemplar-free continual learning},
year = {2023},
publisher = {Curran Associates Inc.},
address = {Red Hook, NY, USA},
booktitle = {Proceedings of the 37th International Conference on Neural Information Processing Systems},
articleno = {288},
numpages = {14},
location = {New Orleans, LA, USA},
series = {NIPS '23}
}

@article{chaudhry2019tiny,
  title   = {On Tiny Episodic Memories in Continual Learning},
  author  = {Chaudhry, Arslan and Rohrbach, Marcus and Elhoseiny, Mohamed and Ajanthan, Thalaiyasingam and Dokania, Puneet K. and Torr, Philip H. S. and Ranzato, Marc'Aurelio},
  journal = {arXiv preprint arXiv:1902.10486},
  year    = {2019}
}

@article{lin2024rer,
  author  = {Wang, Quanziang and Wang, Renzhen and Li, Yuexiang and Wei, Dong and Wang, Hong and Ma, Kai and Zheng, Yefeng and Meng, Deyu},
  title   = {Relational Experience Replay: Continual Learning by Adaptively Tuning Task-Wise Relationship},
  journal = {IEEE Transactions on Multimedia},
  volume  = {26},
  pages   = {9683--9698},
  year    = {2024},
  doi     = {10.1109/TMM.2024.3397048},
  url     = {https://doi.org/10.1109/TMM.2024.3397048}
}

@misc{zhu2022torchdrug,
      title={TorchDrug: A Powerful and Flexible Machine Learning Platform for Drug Discovery}, 
      author={Zhaocheng Zhu and Chence Shi and Zuobai Zhang and Shengchao Liu and Minghao Xu and Xinyu Yuan and Yangtian Zhang and Junkun Chen and Huiyu Cai and Jiarui Lu and Chang Ma and Runcheng Liu and Louis-Pascal Xhonneux and Meng Qu and Jian Tang},
      year={2022},
      eprint={2202.08320},
      archivePrefix={arXiv},
      primaryClass={cs.LG},
      url={https://arxiv.org/abs/2202.08320}, 
}

@inproceedings{zhou2024continual,
  title={Continual Learning with Pre-Trained Models: A Survey},
  author={Zhou, Da-Wei and Sun, Hai-Long and Ning, Jingyi and Ye, Han-Jia and Zhan, De-Chuan},
  booktitle={Proceedings of the International Joint Conference on Artificial Intelligence (IJCAI)},
  pages={8363--8371},
  year={2024}
}

@article{zhou2023revisiting,
author = {Zhou, Da-Wei and Cai, Zi-Wen and Ye, Han-Jia and Zhan, De-Chuan and Liu, Ziwei},
title = {Revisiting Class-Incremental Learning with Pre-Trained Models: Generalizability and Adaptivity are All You Need},
year = {2024},
issue_date = {Mar 2025},
publisher = {Kluwer Academic Publishers},
address = {USA},
volume = {133},
number = {3},
issn = {0920-5691},
url = {https://doi.org/10.1007/s11263-024-02218-0},
doi = {10.1007/s11263-024-02218-0},
journal = {Int. J. Comput. Vision},
month = aug,
pages = {1012–1032},
numpages = {21}
}

@article{mensink2013distance,
  title={Distance-based image classification: Generalizing to new classes at near-zero cost},
  author={Mensink, Thomas and Verbeek, Jakob and Perronnin, Florent and Csurka, Gabriela},
  journal={IEEE Transactions on Pattern Analysis and Machine Intelligence},
  volume={35},
  number={11},
  pages={2624--2637},
  year={2013}
}

@article{wang2025splm,
author = {Wang, Duolin and Pourmirzaei, Mahdi and Abbas, Usman L. and Zeng, Shuai and Manshour, Negin and Esmaili, Farzaneh and Poudel, Biplab and Jiang, Yuexu and Shao, Qing and Chen, Jin and Xu, Dong},
title = {S-PLM: Structure-Aware Protein Language Model via Contrastive Learning Between Sequence and Structure},
journal = {Advanced Science},
volume = {12},
number = {5},
pages = {2404212},
doi = {https://doi.org/10.1002/advs.202404212},
url = {https://advanced.onlinelibrary.wiley.com/doi/abs/10.1002/advs.202404212},
eprint = {https://advanced.onlinelibrary.wiley.com/doi/pdf/10.1002/advs.202404212},
year = {2025}
}

@article{holm2023tree,
    author = {Yeung, Wayland and Zhou, Zhongliang and Mathew, Liju and Gravel, Nathan and Taujale, Rahil and O’Boyle, Brady and Salcedo, Mariah and Venkat, Aarya and Lanzilotta, William and Li, Sheng and Kannan, Natarajan},
    title = {Tree visualizations of protein sequence embedding space enable improved functional clustering of diverse protein superfamilies},
    journal = {Briefings in Bioinformatics},
    volume = {24},
    number = {1},
    pages = {bbac619},
    year = {2023},
    month = {01},
    issn = {1477-4054},
    doi = {10.1093/bib/bbac619},
    url = {https://doi.org/10.1093/bib/bbac619},
    eprint = {https://academic.oup.com/bib/article-pdf/24/1/bbac619/48782812/bbac619.pdf},
}

@book{jolliffe2002principal,
  author    = {Jolliffe, Ian T.},
  title     = {Principal Component Analysis},
  edition   = {2},
  publisher = {Springer},
  year      = {2002},
  doi       = {10.1007/b98835},
  url       = {https://doi.org/10.1007/b98835}
}

@inproceedings{hermosilla2021intrinsic,
title={Intrinsic-Extrinsic Convolution and Pooling for Learning on 3D Protein Structures},
author={Pedro Hermosilla and Marco Sch{\"a}fer and Matej Lang and Gloria Fackelmann and Pere-Pau V{\'a}zquez and Barbora Kozlikova and Michael Krone and Tobias Ritschel and Timo Ropinski},
booktitle={International Conference on Learning Representations},
year={2021},
url={https://openreview.net/forum?id=l0mSUROpwY}
}

@article{yu2023enzyme,
author = {Tianhao Yu  and Haiyang Cui  and Jianan Canal Li  and Yunan Luo  and Guangde Jiang  and Huimin Zhao },
title = {Enzyme function prediction using contrastive learning},
journal = {Science},
volume = {379},
number = {6639},
pages = {1358-1363},
year = {2023},
doi = {10.1126/science.adf2465},
URL = {https://www.science.org/doi/abs/10.1126/science.adf2465},
eprint = {https://www.science.org/doi/pdf/10.1126/science.adf2465},
}

@inproceedings{zhang2023protein,
  title={Protein representation learning by geometric structure pretraining},
  author={Zhang, Zuobai and Xu, Minghao and Jamasb, Arian and Chenthamarakshan, Vijil and Lozano, Aurelie and Das, Payel and Tang, Jian},
  booktitle={International Conference on Learning Representations},
  year={2023}
}

@article{van2024fast,
  title={Fast and accurate protein structure search with Foldseek},
  author={van Kempen, Michel and Kim, Stephanie S and Tumescheit, Charlotte and Mirdita, Milot and Lee, Jeongjae and Gilchrist, Cameron L M and S{\"o}ding, Johannes and Steinegger, Martin},
  journal={Nature Biotechnology},
  volume={42},
  number={2},
  pages={243--246},
  year={2024},
  publisher={Nature Publishing Group}
}

@article{uniprot2023uniprot,
    author = {The UniProt Consortium },
    title = {UniProt: the Universal Protein Knowledgebase in 2023},
    journal = {Nucleic Acids Research},
    volume = {51},
    number = {D1},
    pages = {D523-D531},
    year = {2023},
    month = {01},
    issn = {0305-1048},
    doi = {10.1093/nar/gkac1052},
    url = {https://doi.org/10.1093/nar/gkac1052},
    eprint = {https://academic.oup.com/nar/article-pdf/51/D1/D523/48441158/gkac1052.pdf},
}

@book{webb1992enzyme,
  author    = {Webb, Edwin C.},
  title     = {{Enzyme Nomenclature 1992: Recommendations of the Nomenclature Committee of the International Union of Biochemistry and Molecular Biology on the Nomenclature and Classification of Enzymes}},
  publisher = {Academic Press},
  year      = {1992},
}

@article{ledoit2004well,
title = {A well-conditioned estimator for large-dimensional covariance matrices},
journal = {Journal of Multivariate Analysis},
volume = {88},
number = {2},
pages = {365-411},
year = {2004},
issn = {0047-259X},
doi = {https://doi.org/10.1016/S0047-259X(03)00096-4},
url = {https://www.sciencedirect.com/science/article/pii/S0047259X03000964},
author = {Olivier Ledoit and Michael Wolf},
}

@article{chen2010shrinkage,
author = {Chen, Yilun and Wiesel, Ami and Eldar, Yonina C. and Hero, Alfred O.},
title = {Shrinkage algorithms for MMSE covariance estimation},
year = {2010},
issue_date = {October 2010},
publisher = {IEEE Press},
volume = {58},
number = {10},
issn = {1053-587X},
url = {https://doi.org/10.1109/TSP.2010.2053029},
doi = {10.1109/TSP.2010.2053029},
journal = {Trans. Sig. Proc.},
month = oct,
pages = {5016–5029},
numpages = {14}
}

@article{chen2024pst,
    author = {Hartout, Philip and Chen, Dexiong and Pellizzoni, Paolo and Oliver, Carlos and Borgwardt, Karsten},
    title = {Endowing protein language models with structural knowledge},
    journal = {Bioinformatics},
    volume = {41},
    number = {11},
    pages = {btaf582},
    year = {2025},
    month = {11},
    issn = {1367-4811},
    doi = {10.1093/bioinformatics/btaf582},
    url = {https://doi.org/10.1093/bioinformatics/btaf582},
    eprint = {https://academic.oup.com/bioinformatics/article-pdf/41/11/btaf582/65019961/btaf582.pdf},
}

@article{schmirler2024finetuning,
  author  = {Schmirler, Robert and Heinzinger, Michael and Rost, Burkhard},
  title   = {Fine-Tuning Protein Language Models Boosts Predictions Across Diverse Tasks},
  journal = {Nature Communications},
  volume  = {15},
  pages   = {7407},
  year    = {2024},
  doi     = {10.1038/s41467-024-51844-2},
  url     = {https://doi.org/10.1038/s41467-024-51844-2}
}

@article{yang2024cleancontact,
  author  = {Yang, Yuxin and Jerger, Abby and Feng, Song and Wang, Zixu and Brasfield, Christina and Cheung, Margaret S. and Zucker, Jeremy and Guan, Qiang},
  title   = {Improved Enzyme Functional Annotation Prediction Using Contrastive Learning with Structural Inference},
  journal = {Communications Biology},
  volume  = {7},
  number  = {1},
  pages   = {1690},
  year    = {2024},
  doi     = {10.1038/s42003-024-07359-z},
  url     = {https://doi.org/10.1038/s42003-024-07359-z}
}

@article{wang2025dpfunc,
  author  = {Wang, Wenkang and Shuai, Yunyan and Zeng, Min and others},
  title   = {DPFunc: Accurately Predicting Protein Function via Deep Learning with Domain-Guided Structure Information},
  journal = {Nature Communications},
  volume  = {16},
  number  = {1},
  pages   = {70},
  year    = {2025},
  doi     = {10.1038/s41467-024-54816-8},
  url     = {https://doi.org/10.1038/s41467-024-54816-8}
}

@inproceedings{mcdonnell2023ranpac,
author = {McDonnell, Mark D. and Gong, Dong and Parveneh, Amin and Abbasnejad, Ehsan and van den Hengel, Anton},
title = {RanPAC: random projections and pre-trained models for continual learning},
year = {2023},
publisher = {Curran Associates Inc.},
address = {Red Hook, NY, USA},
booktitle = {Proceedings of the 37th International Conference on Neural Information Processing Systems},
articleno = {526},
numpages = {32},
location = {New Orleans, LA, USA},
series = {NIPS '23}
}

@inproceedings{zhang2023slca,
  author={Zhang, Gengwei and Wang, Liyuan and Kang, Guoliang and Chen, Ling and Wei, Yunchao},
  booktitle={2023 IEEE/CVF International Conference on Computer Vision (ICCV)}, 
  title={SLCA: Slow Learner with Classifier Alignment for Continual Learning on a Pre-trained Model}, 
  year={2023},
  pages={19091-19101},
  doi={10.1109/ICCV51070.2023.01754}}

@inproceedings{wang2022dualprompt,
  title     = {{DualPrompt: Complementary Prompting for Rehearsal-Free Continual Learning}},
  author    = {Wang, Zifeng and Zhang, Zizhao and Ebrahimi, Sayna and Sun, Ruoxi and Zhang, Han and Lee, Chen-Yu and Ren, Xiaoqi and Su, Guolong and Perot, Vincent and Dy, Jennifer and Pfister, Tomas},
  booktitle = {Proceedings of the European Conference on Computer Vision},
  pages     = {631--648},
  year      = {2022}
}

@inproceedings{smith2023coda,
  title     = {{CODA-Prompt: COntinual Decomposed Attention-Based Prompting for Rehearsal-Free Continual Learning}},
  author    = {Smith, James Seale and Karlinsky, Leonid and Gutta, Vyshnavi and Cascante-Bonilla, Paola and Kim, Donghyun and Arbelle, Assaf and Panda, Rameswar and Feris, Rogerio and Kira, Zsolt},
  booktitle = {Proceedings of the IEEE/CVF Conference on Computer Vision and Pattern Recognition},
  pages     = {11909--11919},
  year      = {2023}
}

@inproceedings{wang2024ease,
  author={Zhou, Da-Wei and Sun, Hai-Long and Ye, Han-Jia and Zhan, De-Chuan},
  booktitle={2024 IEEE/CVF Conference on Computer Vision and Pattern Recognition (CVPR)}, 
  title={Expandable Subspace Ensemble for Pre-Trained Model-Based Class-Incremental Learning}, 
  year={2024},
  volume={},
  number={},
  pages={23554-23564},
  doi={10.1109/CVPR52733.2024.02223}}

@inproceedings{sun2025mos,
  author    = {Sun, Hai-Long and Zhou, Da-Wei and Zhao, Hanbin and Gan, Le and Zhan, De-Chuan and Ye, Han-Jia},
  title     = {{MOS}: Model Surgery for Pre-Trained Model-Based Class-Incremental Learning},
  booktitle = {Proceedings of the AAAI Conference on Artificial Intelligence},
  volume    = {39},
  number    = {19},
  pages     = {20699--20707},
  year      = {2025},
  doi       = {10.1609/aaai.v39i19.34281},
  url       = {https://doi.org/10.1609/aaai.v39i19.34281}
}

@inproceedings{rao2019tape,
author = {Rao, Roshan and Bhattacharya, Nicholas and Thomas, Neil and Duan, Yan and Chen, Xi and Canny, John and Abbeel, Pieter and Song, Yun S.},
title = {Evaluating protein transfer learning with TAPE},
year = {2019},
publisher = {Curran Associates Inc.},
address = {Red Hook, NY, USA},
booktitle = {Proceedings of the 33rd International Conference on Neural Information Processing Systems},
articleno = {869},
numpages = {13}
}

@article{rives2021biological,
author = {Alexander Rives  and Joshua Meier  and Tom Sercu  and Siddharth Goyal  and Zeming Lin  and Jason Liu  and Demi Guo  and Myle Ott  and C. Lawrence Zitnick  and Jerry Ma  and Rob Fergus },
title = {Biological structure and function emerge from scaling unsupervised learning to 250 million protein sequences},
journal = {Proceedings of the National Academy of Sciences},
volume = {118},
number = {15},
pages = {e2016239118},
year = {2021},
doi = {10.1073/pnas.2016239118},
URL = {https://www.pnas.org/doi/abs/10.1073/pnas.2016239118},
eprint = {https://www.pnas.org/doi/pdf/10.1073/pnas.2016239118}}

@article{steinegger2017mmseqs2,
  title={MMseqs2 enables sensitive protein sequence searching for the analysis of massive data sets},
  author={Steinegger, Martin and S{\"o}ding, Johannes},
  journal={Nature Biotechnology},
  volume={35},
  number={11},
  pages={1026--1028},
  year={2017}
}

@article{mcdonald2009explorenz,
  title={ExplorEnz: the primary source of the IUBMB enzyme list},
  author={McDonald, Andrew G. and Boyce, Sin{\'e}ad and Tipton, Keith F.},
  journal={Nucleic Acids Research},
  volume={37},
  pages={D593--D597},
  year={2009}
}

@article{gligorijevic2021structure,
  title={Structure-based protein function prediction using graph convolutional networks},
  author={Gligorijevi{\'c}, Vladimir and Renfrew, P. Douglas and Kosciolek, Tomasz and Leman, Julia Koehler and Berenberg, Daniel and Vatanen, Tommi and Chandler, Chris and Taylor, Bryn C. and Fisk, Ian M. and Vlamakis, Hera and Xavier, Ramnik J. and Knight, Rob and Cho, Kyunghyun and Bonneau, Richard},
  journal={Nature Communications},
  volume={12},
  pages={3168},
  year={2021}
}

@inproceedings{hayes2020lifelong,
  title={Lifelong Machine Learning with Deep Streaming Linear Discriminant Analysis},
  author={Hayes, Tyler L. and Kanan, Christopher},
  booktitle={Proceedings of the IEEE/CVF Conference on Computer Vision and Pattern Recognition Workshops (CVPRW)},
  pages={220--221},
  year={2020}
}

@inproceedings{panos2023first,
  title={First Session Adaptation: A Strong Replay-Free Baseline for Class-Incremental Learning},
  author={Panos, Aristeidis and Kobe, Yuriko and Reino, Daniel Olmeda and Aljundi, Rahaf and Turner, Richard E.},
  booktitle={Proceedings of the IEEE/CVF International Conference on Computer Vision (ICCV)},
  pages={18820--18830},
  year={2023}
}

@inproceedings{momeni2025continual,
  title={Continual Learning Using a Kernel-Based Method Over Foundation Models},
  author={Momeni, Saleh and Mazumder, Sahisnu and Liu, Bing},
  booktitle={Proceedings of the AAAI Conference on Artificial Intelligence},
  year={2025}
}

@misc{gao2026vision,
  title={Do Vision {CIL} Methods Transfer to Protein? {A} Diagnostic Benchmark of Frozen Protein Encoders},
  author={Gao, Ziyuan},
  howpublished={NeurIPS 2026 Workshop on Continual Learning for Foundation Models and Agents (non-archival)},
  note={arXiv:2610.18879},
  year={2026}
}

@inproceedings{gao2026prompt,
  title={Prompt-Aware Adaptive Elastic Weight Consolidation for Continual Learning in Medical Vision-Language Models},
  author={Gao, Ziyuan and Morel, Philippe},
  booktitle={MultiMedia Modeling (MMM 2026), Part I},
  series={Lecture Notes in Computer Science},
  volume={16412},
  pages={349--363},
  publisher={Springer},
  year={2026},
  doi={10.1007/978-981-95-6950-2_25}
}

@inproceedings{gao2026medpeft,
  title={{MedPEFT-CL}: Dual-Phase Parameter-Efficient Continual Learning with Medical Semantic Adapter and Bidirectional Memory Consolidation},
  author={Gao, Ziyuan and Morel, Philippe},
  booktitle={Proceedings of the IEEE/CVF Winter Conference on Applications of Computer Vision (WACV)},
  pages={7699--7708},
  publisher={IEEE},
  year={2026},
  doi={10.1109/WACV61042.2026.00743}
}

@inproceedings{gao2026medcrp,
  title={{MedCRP-CL}: Continual Medical Image Segmentation via {B}ayesian Nonparametric Semantic Modality Discovery},
  author={Gao, Ziyuan},
  booktitle={Proceedings of the 43rd International Conference on Machine Learning (ICML)},
  series={Proceedings of Machine Learning Research},
  volume={306},
  pages={33385--33403},
  publisher={PMLR},
  year={2026},
  url={https://proceedings.mlr.press/v306/gao26s.html}
}
